\documentclass{article} 
\usepackage{iclr2027_conference,times}
\newcommand{\ourmethod}{\texttt{FS-VAE}}
\newcommand{\fiveonetwo}{$512^2$}
\newcommand{\twofivesix}{$256^2$}
\newcommand{\tentwentyfour}{$1024^2$}
\newcommand{\ldistill}{$\mathcal{L}_{\mathrm{dist}}$}
\usepackage[table]{xcolor}
\usepackage[most]{tcolorbox}
\usepackage{ulem}
\usepackage[dvipsnames]{xcolor}
\usepackage{wrapfig}

\usepackage{enumitem}

\usepackage{xspace}
\newcommand{\eg}{e.g.\@\xspace}
\newcommand{\ie}{i.e.\@\xspace}

\usepackage{booktabs, xcolor, colortbl}

\definecolor{hdrgray}{gray}{0.92}
\definecolor{grouptint}{RGB}{235,242,250}
\definecolor{rulegray}{gray}{0.45}

\definecolor{hdrgray}{gray}{0.90}
\definecolor{sectiontint}{RGB}{226,235,247}   
\definecolor{grouptint}{RGB}{243,246,250}     
\definecolor{ourstint}{RGB}{233,245,233}      
\definecolor{teachertint}{RGB}{252,246,229}   
\definecolor{rulegray}{gray}{0.40}
\definecolor{teacherbg}{HTML}{EEF2F7}
\definecolor{groupbg}{HTML}{F5F5F5}
\definecolor{bestbg}{HTML}{DFF0E0}
\definecolor{grouptext}{HTML}{4A5A70}
\definecolor{gaintext}{HTML}{2E7D32}
\newcommand{\best}[1]{\cellcolor{bestbg}\textbf{#1}}
\newcommand{\gain}[2]{\phantom{\textsubscript{#2}}#1\textsubscript{{\color{gaintext}#2}}}

\usepackage{booktabs}

\usepackage{amsmath,amsfonts,bm}

\def\eqref#1{equation~\ref{#1}}

\def\1{\bm{1}}

\DeclareMathAlphabet{\mathsfit}{\encodingdefault}{\sfdefault}{m}{sl}
\SetMathAlphabet{\mathsfit}{bold}{\encodingdefault}{\sfdefault}{bx}{n}

\usepackage{booktabs}
\usepackage{hyperref}
\usepackage{url}
\usepackage{graphicx} 
\usepackage{xcolor}   
\usepackage{float}    

\usepackage{lipsum} 

\title{Frequency-Steered VAEs: Restoring Fine Details in Low-Resolution Latents}

\author{Anonymous Authors}

\author{Manushree Vasu$^{1}$, Vicky Kalogeiton$^{2}$, Hovhannes Margaryan$^{2,3}$, Dahye Kim$^{1}$, Deepti Ghadiyaram$^{1}$ \\
$^{1}$Boston University, USA \\
$^{2}$LIX, \'{E}cole Polytechnique, CNRS, IP Paris, France \\
$^{3}$Team ARAI, Universit\'{e} Paris-Saclay, CNRS, LISN, France
}

\iclrfinalcopy 
\begin{document}

\maketitle
{\renewcommand{\thefootnote}{}\footnotetext{\href{https://manushree635.github.io/fs-vae/}{Project page}}}

\begin{figure}[!h]
    \centering
    \includegraphics[width=1.0\linewidth]{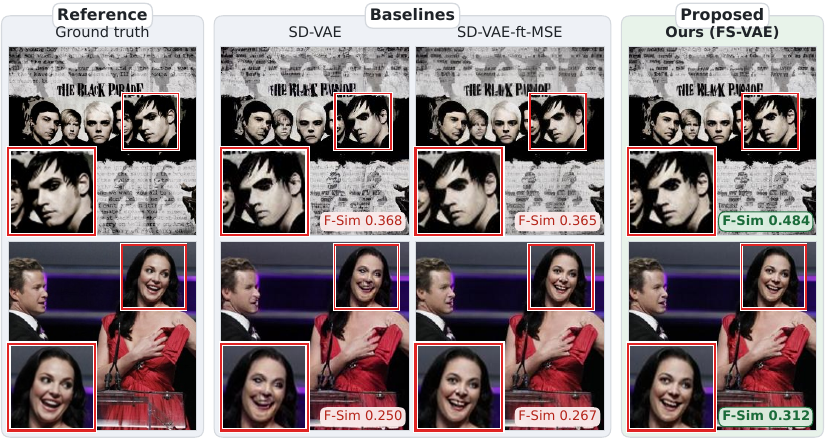}
    \vspace{-0.2in}
    \caption{\small\textbf{\ourmethod} recovers the fine-grained detail lost at low resolution by steering frequency information during the decoding stage of the variational autoencoder (VAE), through a cross-resolution distillation setup. Results are shown for SD-VAE~\citep{rombach2022highresolution}, SD-VAE-ft-MSE~\citep{sdmse}, and {\ourmethod} at \twofivesix on TokBench~\citep{tokbench2025}. We report the face similarity (F-Sim) between the generated and ground truth (cropped) faces. Notice how as the face sizes decrease, the baselines struggle to reconstruct crucial details such as the shape of the eyes and teeth. {\ourmethod} is a light-weight plug and play upgrade where just the VAE's decoder is finetuned to recover high-frequency details from the latent at its native resolution, without expanding the channels, relying on external foundation models, or retraining the downstream diffusion model.}
    \label{fig:teaser}
\end{figure}

\begin{abstract}
Latent diffusion models (LDM) rely on VAEs to compress visual inputs for computational efficiency, which is particularly consequential for very high resolution visual inputs. Through an in-depth interpretability analysis, we show that this compression disproportionately degrades high-frequency information at lower spatial resolutions, discarding fine details such as facial features or text patterns. Building on this insight, we propose a \textup{cross-resolution finetuning framework} we call \textbf{\ourmethod} that uses a higher-resolution VAE as a teacher to supervise its lower-resolution counterpart, recovering lost frequency information via a band-wise \textit{steerable-pyramid objective}. \ourmethod\ enables richer reconstruction from low-resolution latents without expanding channel dimensions, reference encoders, external models, or retraining downstream diffusion architectures. Furthermore, we analyze the impact of distinct loss objectives on reconstruction quality and demonstrate our approach's generalizability across diverse image and video VAEs. By preserving the original architecture and latent dimensionality, \ourmethod\ acts as an efficient, plug-and-play replacement for existing LDM pipelines.
\end{abstract}

\section{Introduction} \label{sec:intro}
A latent diffusion model can only generate what its variational autoencoder (VAE) can decode. Yet a VAE can produce an image that looks plausible while discarding structural and frequency information present in its input. Figure~\ref{fig:teaser} makes the distinction visible: when an image is reconstructed at {\twofivesix}, facial details such as eyelashes and the edges of the mouth disappear, while the face remains recognizable at a glance. This is crucial for latent diffusion  models~\citep{rombach2022highresolution,podell2024sdxl,esser2024scaling,flux2024}: their computational efficiency comes from compressing visual inputs into compact, low-dimensional latents, which the VAE decoder must then map back to pixels. If a detail is lost in that process, the perceptual quality of the reconstruction can conceal the limitation of the representation.

Although training generative models on billion-scale, high-resolution visual inputs has become the norm~\citep{fluxcontext,sd35}, application domains such as satellite imagery, security, and edge-deployed models still largely operate on low-resolution images. In these scenarios, current VAEs, pretrained on higher-resolution images, are therefore applied to low-resolution inputs for which preserving fine detail is particularly difficult. Standard reconstruction metrics, whether pixel-level (PSNR, SSIM~\citep{ssim}) or feature-based (LPIPS~\citep{lpips}), are poor at capturing this loss, as they measure overall similarity rather than the fine details that identity depends on.
TokBench~\citep{tokbench2025} quantifies this degradation on $12,398$ face- and text-rich images: even for the strongest autoencoders (SD3.5~\citep{sd35}, FLUX.1~\citep{flux2024}), identity similarity between an image and its reconstruction falls from $0.96$ at {\tentwentyfour} to $0.76$ at {\twofivesix}, with the sharpest drop for the smallest faces.

This raises a natural question: \textit{what exactly does the VAE discard 
in low-resolution visual inputs?} We investigate this by comparing VAE reconstructions across resolutions, and find that the information loss is not distributed uniformly across the frequency spectrum. The \textbf{VAE disproportionately discards high-frequency information}, such as edges, textures, and fine structural detail, while low-frequency content (coarse shape, color, layout) remain relatively well preserved. Consequently, this results in a reconstruction that retains the image’s overall appearance but loses the details that make it sharp and distinctive, often leading to blurriness, texture collapse, and loss of fine detail  (Figure~\ref{fig:teaser}).

Our investigation leads way to a further question: Can we recover the missing details \emph{without changing the latent or retraining the diffusion model?}
Therefore, we look for a solution that requires no additional latent channels, reference encoders, or external super-resolution model, such that it stays computationally efficient at test-time and fully compatible with currently adopted diffusion models.
A model capable of enriching low-resolution latents to match the richness of their higher-resolution counterparts also offers a further benefit: achieving the same generative visual quality using more compact latents (\eg, with a downsampling factor $f$, a {\fiveonetwo} image yields a $\frac{512}{f}\times\frac{512}{f}$ latent, while a {\twofivesix} image yields a $\frac{256}{f}\times\frac{256}{f}$ latent, \ie, $4\times$ fewer latent tokens), which could be particularly beneficial for long-form video generative models.  


To this end, we introduce Frequency-Steered VAE (\textbf{\ourmethod}), a cross-resolution finetuning framework. \ourmethod\ treats a VAE's high-resolution ({\fiveonetwo}) reconstruction as a \textit{teacher signal} for its lower-resolution ({\twofivesix}) counterpart and uses a band-wise steerable-pyramid objective with a relative loss that prevents the stronger low-frequency coefficients from dominating training and specifically recovering the high-frequency content, as indicated by our investigation. We present a thorough analysis of the challenges involved in focusing solely on recovering high-frequency signal across both image and video VAEs, indicating that the identified high-frequency degradation is a general property of resolution-reduced VAE compression rather than an artifact of a particular architecture. {\ourmethod} is a general, lightweight, plug-and-play upgrade, fully compatible with existing image and video diffusion models (Fig.~\ref{fig:teaser}). In summary, our contributions are:
\begin{itemize}[nosep]
    \item To quantify information loss in low-resolution VAE reconstructions, we conduct a steerable pyramid band-swap test across frequency subbands. We show that reconstruction degradation is concentrated in a few mid-to-fine frequency bands and the loss is most severe in architectures with lower latent channel dimensions. 
    \item We introduce {\ourmethod}, which recovers this detail \textbf{without} requiring channel expansion, reference encoders, external models, or retraining of any downstream diffusion model. 
    changing the latent. Instead, we use a self-distillation approach that uses high-resolution reconstructions as soft targets, and band-wise steerable pyramid loss designed to explicitly recover high-frequency information.
    \item As a flexible plug-and-play method, {\ourmethod} generalizes across both image and video VAEs. Fine-tuning only the decoder avoids latent drift and maintains compatibility with pretrained diffusion pipelines. Evaluations on TokBench~\citep{tokbench2025}, {\ourmethod} improves facial identity preservation and boosts face similarity by up to \textcolor{ForestGreen}{10.2\%} on small faces while producing perceptually better image and video outputs.     
\end{itemize}
\section{Related Work}
\label{sec:related_work_old}
Latent Diffusion Models (LDMs)~\citep{rombach2022highresolution} established the paradigm of compressing visual input into a lower-dimensional latent space using a variational autoencoder (VAE) and performing the diffusion process in this representation, substantially reducing computational cost compared to pixel-space diffusion.  A broad line of work has sought to improve generative autoencoders through architectural advances, improved training objectives and recipes, large-scale and higher-quality training data, and increased representational capacity~\citep{podell2024sdxl, sd35, bfl2024flux1dev, bfl2026flux2klein,eqvae2025}.

\noindent \textbf{Semantic and Representation Alignment:}
Several works improve latent structure by leveraging pretrained visual representations. VA-VAE~\citep{vavae2025} regularizes VAE latents toward DINO features, while RAE~\citep{rae2025} and AlignTok~\citep{aligntok2026} build generative representations from pretrained vision foundation models. REPA-E~\citep{repae2025} extends representation alignment to joint autoencoder and diffusion training, directly shaping the latent space for generation. Separately, EQ-VAE~\citep{eqvae2025} introduces equivariance regularization to encourage consistency under spatial transformations. While these approaches improve semantic structure and diffusability, they do not explicitly target the preservation of fine-grained visual details.

\noindent \textbf{Increasing Latent Capacity:}
Increasing latent channel capacity improves fine-grained reconstruction but produces higher-dimensional representations that can be more challenging for diffusion models to learn~\citep{vavae2025,davae2026, Lai_2026_CVPR}. SR-VAE~\citep{srvae2025} attributes this degradation to excessive high-frequency components in expanded latent spaces and promotes scale-invariant decoding to suppress them. FreqWarm~\citep{Lai_2026_CVPR} provides a complementary perspective, showing that although excessive high-frequency components can interfere with other frequencies, high-frequency latent information remains important for fine-grained reconstruction. DA-VAE~\citep{davae2026} addresses this reconstruction--diffusability trade-off by expanding latent capacity while aligning the new representation with the pretrained VAE space. Despite their effectiveness, these approaches involve changes to the architecture, the latent structure, thereby limiting their direct applicability to existing pretrained diffusion pipelines. Our goal with {\ourmethod} is to minimize the architectural changes required for downstream diffusion adaptation.



\noindent \textbf{Frequency-Aware VAE Representations:} Fourier- and wavelet-based objectives improve perceptual fidelity and fine-grained generation for VAEs~\citep{ffl2021, frequencyVAE, lin2023,litevae2024,kiruluta2025waveletbasedvariationalautoencodershighresolution, wfvae2025}. DeBaT~\citep{favae} attributes the loss of fine-grained detail to a low-frequency bias in VAEs and decouples low and high frequencies into separate pathways. However, its frequency-specific architecture and diffusion training prevent use with pretrained models. Spectrum Matching~\citep{ning2026spectrum} studies frequency structure for latent diffusability, introducing spectrum-matching objectives to regulate the latent spectrum and align the latent and image spectra. They improve diffusability; we target the fine-grained, identity-bearing detail lost when a VAE operates at lower resolution.

\section{Investigation: What Low-Resolution VAEs Lose}
\label{sec:band_swap}
\begin{figure}
    \centering
    \includegraphics[width=0.8\linewidth]{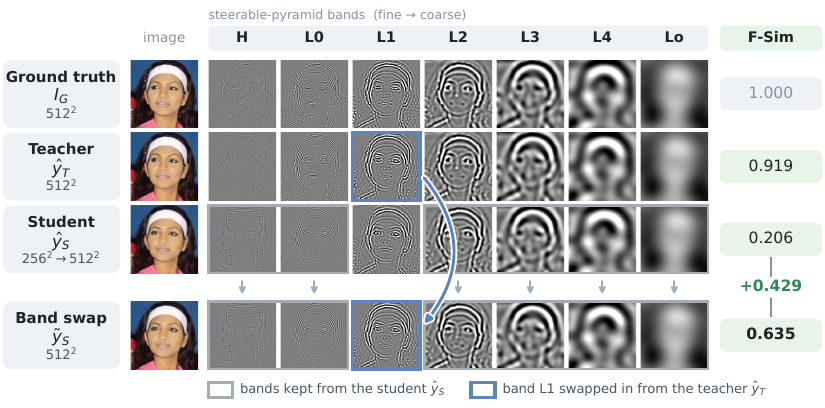}
    \vspace{-0.2in}
    \caption{\small \textbf{Frequency Band Swap Test:} 
    We decompose each image with a complex steerable pyramid into a highpass residual $H$, five oriented levels $L0$--$L4$, and a lowpass residual $Lo$. Then
  replace an individual frequency band in the student reconstruction ($\hat{y}_S$), from either the teacher reconstruction ($\hat{y}_T$),  or ground truth $I_G$, leaving the other bands untouched (blue frames). In this example, just swapping the $L1$ band increases the absolute F-Sim by \textbf{0.43}. Repeating this for every band over $1000$ images from the TokBench\citep{tokbench2025}, we localize where in the spectrum low-resolution VAEs lag.  
  }
        \label{fig:bandswap-method}
    \vspace{-0.2in}
\end{figure}

\noindent\textbf{Steerable pyramid decomposition:} Encoding images at {\twofivesix} rather than {\fiveonetwo} leads to a notable loss of high-frequency detail during VAE reconstruction (Figure~\ref{fig:teaser}). Because raw RGB representations cannot isolate \textit{how} and \textit{where} these fine-grained structural details are lost, we analyze frequency degradation using the steerable pyramid transform~\citep{93808, 119725, steerable, portilla2000texture}. The steerable pyramid is an invertible, shift-invariant multi-scale operator $\mathcal{\textbf{P}}$ that decomposes an image into spatial frequency subbands and orientations (Figure~\ref{fig:bandswap-method}). For $S$ spatial frequencies and $O$ orientations, $\mathcal{\textbf{P}}$ yields coefficient maps $\{P_k\}_{k \in \mathcal{K}}$, where $|\mathcal{K}| = SO + 2$ accounts for the $SO$ oriented subbands alongside residual high-pass ($H$) and low-pass ($Lo$) bands.

\noindent \textbf{Setup:} To conduct our diagnostic study, we apply steerable pyramid decompositions to $512^2$ ground-truth images ($I_G$), their corresponding VAE reconstructions at $512^2$ ($\hat{y}_T$, the teacher signal), and $256^2$ VAE reconstructions upsampled to $512^2$ ($\hat{y}_S$, the student signal). Each image is decomposed into a residual high-pass band $H$, $S = 5$ octave-spaced frequency levels ($L0$--$L4$, centered at $128$, $64$, $32$, $16$, and $8$ cycles per image), and a residual low-pass band $Lo$ ($< 6$ cpi). Each intermediate level is split across $O = 4$ orientations. Because the steerable pyramid transform is fully invertible, an image can be reconstructed even when a subset of its decomposed frequency subbands is replaced with subbands from another image. We leverage this and \emph{systematically swap subbands} from the teacher $\hat{y}_T$ or ground-truth image $I_G$ into the student reconstruction $\hat{y}_S$ (Figure~\ref{fig:bandswap-method}). Following each swap, we quantify identity preservation using the TokBench metric (F-Sim)~\citep{tokbench2025}, defined as the cosine similarity between face-recognition embeddings of $\tilde{y}_S$   and $I_G$. 

This intervention is conceptually analogous to activation patching in interpretability literature~\citep{patching1, patching2}, which has been widely applied to LLMs and recently extended to text-to-image and video models~\citep{tang2023daam, Gandikota_2024_WACV}. To our knowledge, this is the first interpretability-driven causal analysis to localize frequency-band loss in low-resolution VAE reconstructions. We conduct this analysis on $1,000$ images cropped to {\fiveonetwo} from the TokBench face subset, computing F-Sim across all faces in each image.

\begin{figure}
    \centering
    \includegraphics[width=0.85\linewidth]{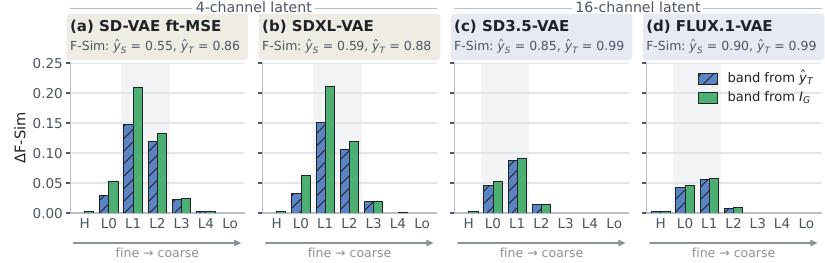}
    \vspace{-0.1in}
    \caption{\small \textbf{Average F-Sim gains} on $1000$ face images from TokBench~\citep{tokbench2025} obtained from swapping bands between the original, higher-resolution image ($I_G$) or it's corresponding VAE reconstruction ($\hat{y}_T$) and the lower-resolution counterpart ($\hat{y}_S$). Notice how mid- to higher frequency bands such as $L1$ and $L2$ are the bands where signal is lost in a lower-resolution, 4-channel latent VAEs , while $L0$ and $L1$ is where most information is lost in low-resolution 16-channel VAEs.}
    \label{fig:bandswap}
\end{figure}

\noindent\textbf{Findings: Where is face identity lost?} Figure~\ref{fig:bandswap} plots the \textbf{absolute F-Sim gain} achieved by swapping individual student subbands in $\hat{y}_S$ with corresponding bands from $\hat{y}_T$ or $I_G$. We observe several key insights. First, swapping directly from ground truth $I_G$ consistently yields higher F-Sim gains than swapping from $\hat{y}_T$, revealing that high-frequency identity information is degraded even in $512^2$ teacher reconstructions. Second, for 4-channel VAEs like SD-VAE (\texttt{ft-MSE})~\citep{sdmse} and SDXL~\citep{podell2024sdxl}, performance gains concentrate heavily in the mid-to-fine subbands $L1$ and $L2$. For example, swapping $L1$ from $\hat{y}_T$ raises F-Sim by \textcolor{ForestGreen}{$+0.147$} ($+0.208$ from $I_G$), while $L2$ yields gains of $+0.118$ ($+0.132$ from $I_G$). In contrast, $L0$ and $L3$ contribute only $\sim +0.031$, while $H$, $L4$, and $Lo$ provide negligible improvements—confirming that information loss at {\twofivesix} resides primarily in mid-to-fine frequencies. Third, 16-channel VAEs such as SD3.5~\citep{sd35} and FLUX.1~\citep{flux2024} exhibit a similar profile, however, with more finer bands ($L0$ and $L1$). Their gains are smaller due to their higher latent capacity.

\begin{figure}[H]
\centering
\footnotesize
\scriptsize
\begin{tcolorbox}[
    enhanced,
    width=\columnwidth,
    colback=purple!3,
    colframe=purple!55!black,
    boxrule=0.6pt,
    arc=2.2pt,
    left=6pt,
    right=6pt,
    top=5pt,
    bottom=4pt,
    title=\textbf{Takeaways from Interpretability Analysis of VAEs},
    coltitle=black,
    colbacktitle=purple!10,
    fonttitle=\footnotesize,
    attach boxed title to top left={xshift=4pt,yshift=-2pt},
    boxed title style={
        enhanced,
        boxrule=0pt,
        arc=1.5pt,
        colframe=purple!10,
        colback=purple!10
    }
]
\begin{enumerate}
    \setlength\itemsep{0.45em}
    \setlength\parskip{0pt}
    \setlength\parsep{0pt}
    \setlength\topsep{2pt}
    \setlength\leftmargin{1.2em}
    \item The loss of information between the {\twofivesix} and {\fiveonetwo} reconstructions can be precisely localized in the frequency domain.
    \item Most information is lost in the mid- to high-frequency bands of low-resolution VAEs.
    \item The loss of high frequency information is more pronounced in lower capacity VAEs.
\end{enumerate}
\end{tcolorbox}
\vspace{-3mm}
\end{figure}

\section{Method}
\label{sec:approach}
The band-swap test \underline{pinpoints exactly where information is lost} in low-resolution latents and demonstrates how recovering this from high-resolution latents improves reconstruction quality. This analysis lays the foundation for our proposed frequency-domain distillation loss, detailed below.




\subsection{Stage 1: Self-Distillation in the Frequency Bands}
\label{sec:stage1}

Our goal is to transfer high-frequency details from a high-resolution teacher to a lower-resolution student via self-distillation. However, standard VAE fine-tuning relies heavily on spatial pixel losses such as MSE or $\ell_1$, which treat all frequencies uniformly and fail to enforce targeted recovery of specific frequency bands~\citep{sdmse, esser2021vqgan}. Thus, we introduce a \underline{frequency- and orientation-aware distillation loss} computed directly on the steerable pyramid decompositions of the teacher and student reconstructions.

As noted in Sec.~\ref{sec:band_swap}, $\hat{y}_T$ and $\hat{y}_S$ denote the VAE reconstructions of the teacher and student models respectively. We extract each subband $k$'s magnitude map of $\hat{y}_T$, denoted as $a_k^{T} = \big\vert{} P_k(\hat{y}_T) \big\vert{}$ and of student's reconstruction $\hat{y}_S$, denoted as $a_k^{S} = \big\vert{} P_k(\hat{y}_S)  \big\vert{}$, where $|\cdot|$ is a complex modulus operator. These magnitude maps isolate spatial energy across different frequencies and serve as core components for our distillation loss ({\ldistill}). For each sub-band $k$, we take the pixel wise error on the magnitude maps between the teacher and student, normalized by the teacher's energy in that band:
\begin{equation}
r_k = \frac{\big\langle\, | a_k^{T} - a_k^{S} | \,\big\rangle}
           {\big\langle\, a_k^{T} \,\big\rangle + \varepsilon},
\label{eq:relband}
\end{equation}
where $\langle\cdot\rangle$ denotes spatial mean. The loss is the weighted mean over bands:
\begin{equation}
\mathcal{L}_{\mathrm{dist}}
= \frac{\sum_{k} \omega_k\, r_k}{\sum_{k} \omega_k},
\label{eq:strloss}
\end{equation}

\begin{figure}[t]
    \centering
    \includegraphics[width=0.95\linewidth]{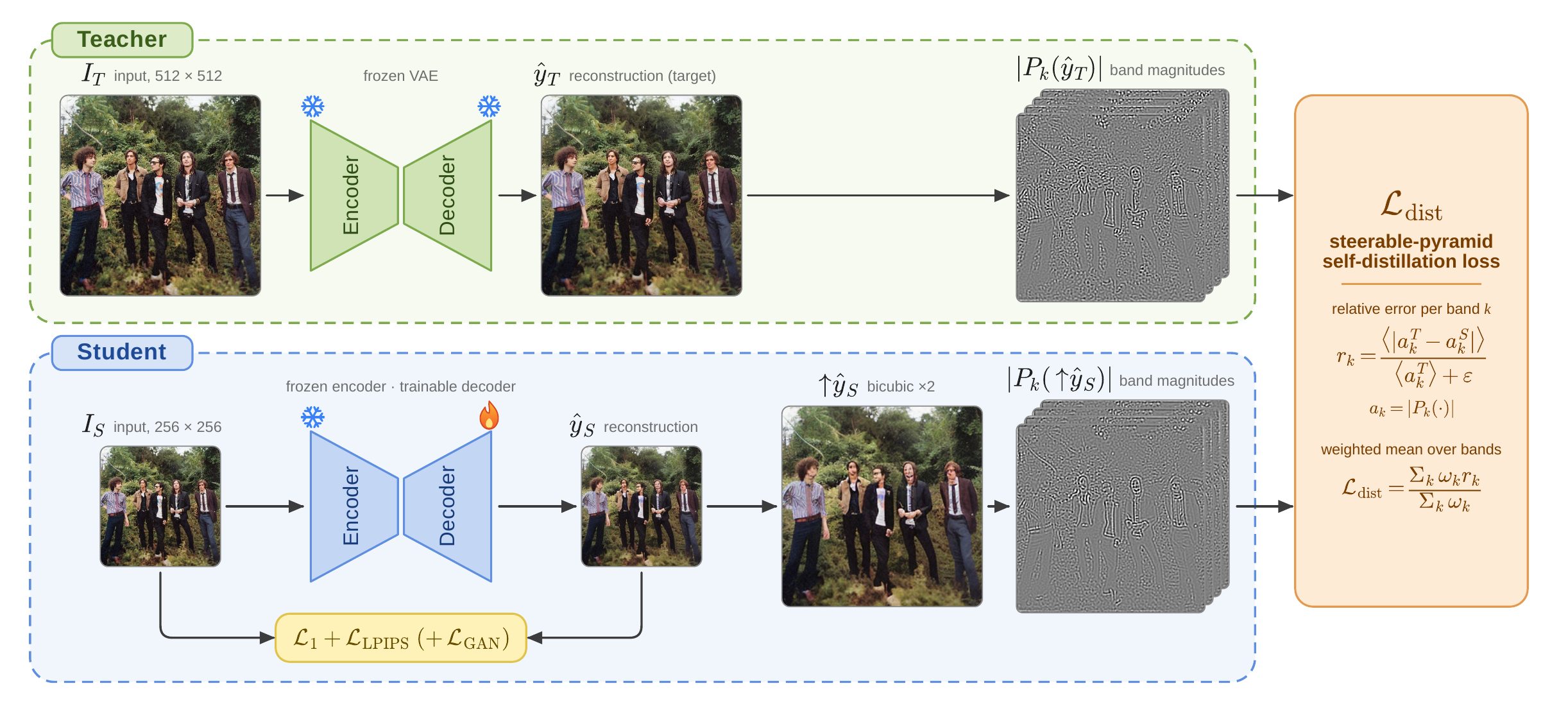}
    \vspace{-0.2in}
    \caption{\small \textbf{Overview of {\ourmethod}:} The teacher (top) is a frozen VAE which takes a higher-resolution image and it's reconstruction is the target for our frequency loss. The student (bottom) encodes the same image at a lower resolution with the same frozen encoder, and only its decoder is trained. Steerable Pyramid operator is applied on both the student and teacher reconstructions and the difference between their magnitude maps is penalized.} 
    \label{fig:method}
\end{figure}

$r_k$ is formulated as a \emph{relative} metric because coefficient values in low-frequency bands are significantly larger than those in high-frequency bands, which would otherwise cause low frequencies to dominate the gradient. The normalization in Eq.~\ref{eq:relband} ensures critical bands are not underrepresented in the optimization objective. The weight ($\omega_k$) of each band can be explicitly set or tuned (more in Sec.~\ref{sec:setup}). The overall training objective now becomes 
\begin{equation}
\mathcal{L}
\;=\;
\lambda_{\mathrm{rec}}\,\mathcal{L}_{\mathrm{L1}}
+ \lambda_{\mathrm{lp}}\,\mathcal{L}_{\mathrm{LPIPS}}
+ \lambda_{\mathrm{dist}}\,\mathcal{L}_{\mathrm{dist}},
\end{equation}
with the first two terms are computed against the ground truth input of the student. As illustrated in Figure~\ref{fig:method}, both the teacher and the student models share the same pretrained autoencoder, differing only in the resolution of the input image. Consequently, their respective latents maintain identical channel counts and downsampling factors, differing only in spatial resolutions. To account for the resolution mismatch between the teacher and student outputs, we upsample $\hat{y}_S$ via bicubic interpolation\footnote{we explored other interpolation techniques like PixelShuffle~\citep{pixelshuffle} but it did not make a difference in the VAE reconstruction quality.} to match the teacher's resolution. 

\noindent \textbf{Why fine-tune only the decoder?} Following \citep{sdmse}, freezing the encoder preserves the underlying latent representation, prevents latent space drift, and eliminates the need to retrain downstream diffusion models bound to the original latent space \citep{rombach2022highresolution}. Restricting fine-tuning to the decoder also allows effective adaptation to domain-specific datasets without degrading cross-domain generalizability\citep{ni2023conditional}. See Appendix \ref{app:gen_examples} for generation results.


\subsection{Stage 2: Adversarial Post-Tuning}
\label{sec:stage2}
\begin{figure}
    \centering
    \includegraphics[width=0.7\linewidth]{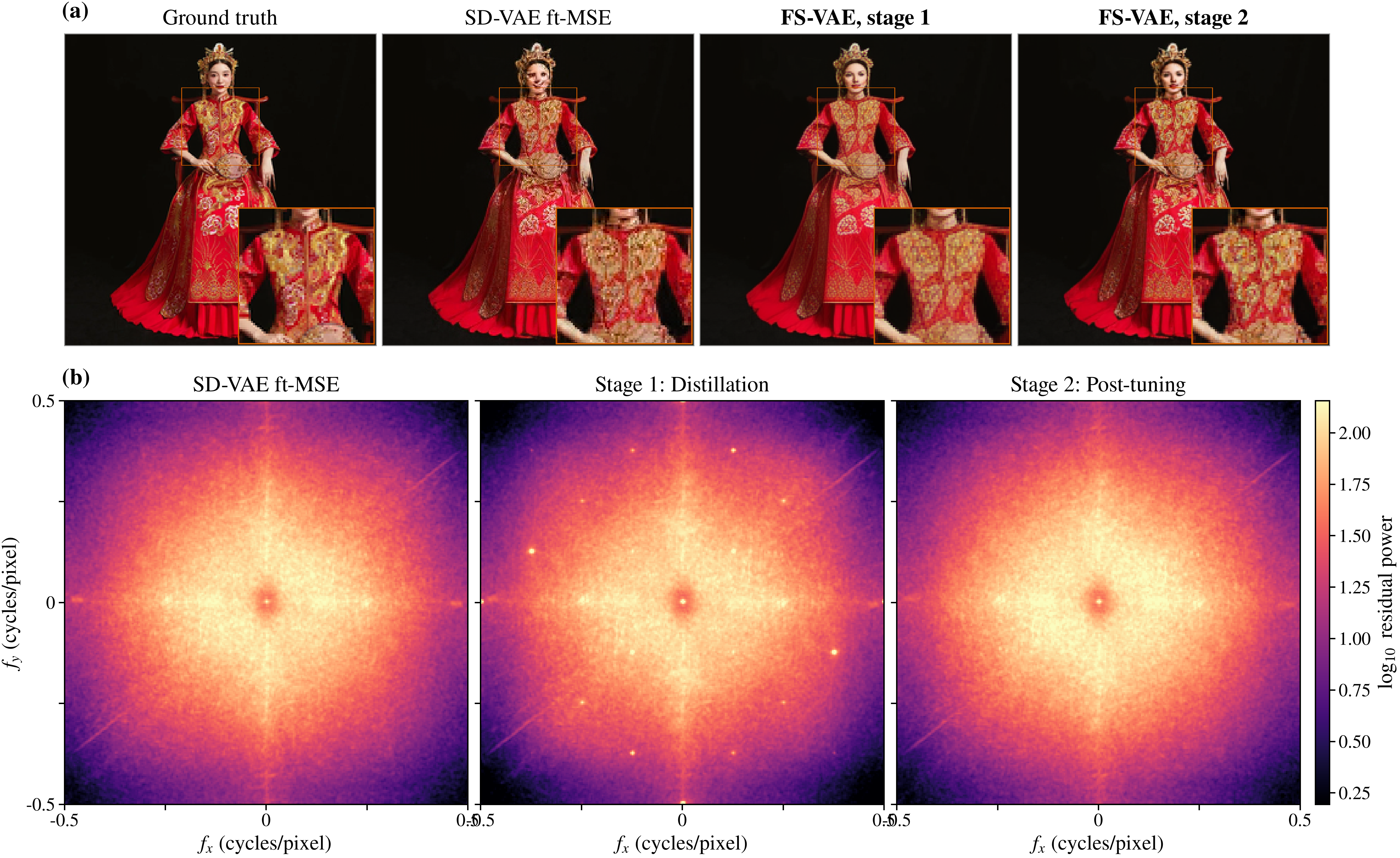}
    \vspace{-0.1in}
    \caption{\small We illustrate \textbf{(a) high-frequency artifacts} that Stage 1 introduces in $4$ channel VAEs, this motivates our adversarial post-tuning step, described in Sec.~\ref{sec:stage2}. The GAN loss removes the artifact and enhances the texture.
    \textbf{(b) Power spectrum of the residual:} We compute residual maps by subtracting the ground truth and reconstructed images, then applying Fast Fourier Transform on them. We calculate the power at each spatial frequency averaged over $200$ images. Notice the bright spots after Stage 1 of training, which are eliminated after Stage-2 of training. $f_x$ and $f_y$ are the horizontal and vertical frequencies in cycles per pixel.}
    \vspace{-0.2in}
    \label{fig:residual_spectrum}
\end{figure}

While Stage 1 successfully recovers the missing high frequency details, we empirically observe that in lower capacity (i.e., 4-channel) VAEs, $L_{dist}$ introduces a subtle periodic grain artifact across the reconstructed image (Fig.~\ref{fig:residual_spectrum} (a)). To diagnose the origin of this pattern, we analyze the 2D Fast Fourier Transform (FFT) of the reconstruction residual ($I_S - \hat{y}_S$). Specifically, we compute the squared magnitude of the residual FFT, average it across 200 images, and visualize the result on a logarithmic scale with zero frequency at the center. Notice from Fig.~\ref{fig:residual_spectrum} (b) how, compared to the baseline, the Stage 1 residual magnitude spectrum reveals prominent, localized bright spots at higher frequency regions. We hypothesize that this behavior arises particularly in low-capacity VAEs because forcing the decoder to match the teacher's high-resolution energy profile constrains the total power per frequency band, but does not impose any constraint on \emph{where} within the band that energy should be allocated. This manifests as concentrated localized energy generating periodic spatial artifacts. To eliminate these artifacts, we briefly post-tune the decoder using a compound objective comprising the standard $\ell_1$ reconstruction loss~\citep{rombach2022highresolution}, LPIPS perceptual loss~\citep{lpips}, and a PatchGAN adversarial loss~\citep{pix2pix}. The PatchGAN term, particularly, enforces realistic local texture statistics by penalizing non-natural spectral distributions, effectively suppressing high-norm spectral spikes and restoring clean spatial reconstructions.

\section{Experiments} \label{sec:experiments}

\subsection{Training Setup}
\label{sec:setup}


\noindent \textbf{Models:}
For image experiments, we train on the Stable Diffusion autoencoder (KL-f8) with the improved \texttt{ft-MSE} weights~\citep{sdmse} which yields compression of $1{\times}8{\times}8$ and  4-channel latents. We specifically chose this model as our baseline as it is finetuned for improving facial reconstructions and serves as a direct comparison. We also report results on SDXL-VAE~\citep{podell2024sdxl}. For video experiments, we use Wan~2.1 VAE~\citep{wan2025wanopenadvancedlargescale}, a causal 3D autoencoder with $4{\times}8{\times}8$ compression and a 16-channel latent. Additionally, to highlight the plug and play nature of our method, we also apply {\ourmethod} to RefDecoder~\citep{fan2026refdecoderenhancingvisualgeneration}, a reference-conditioned decoder for Wan~2.1 latent space, by adding our objective on top of its training loss. 

\noindent \textbf{Data:}
For the image experiments with SD-VAE ft-MSE, we train on a subset of $\sim 1M$ images from the 50M LAION-Face~\citep{laion-face} collection. Each image is then resized to the two resolutions used during training ($512^2$ and $256^2$), for teacher and student, respectively. SDXL-VAE training details are in Appendix \ref{sec:app-implementation}. For video VAEs, we train on HumanVid~\citep{wang2024humanviddemystifyingtrainingdata} a 20K human-centric videos, keeping the human-centric domain. The teacher and student resolutions during the training: $832{\times}480{\times}5$ and $416{\times}240{\times}5$. More details in Appendix \ref{sec:app-implementation}. While Section~\ref{sec:band_swap} showed that mid-to-high frequency bands are most critical, empirical results demonstrate that maintaining non-zero loss weights ($\omega_k$) across all subbands yields perceptually smoother reconstructions. 

\noindent \textbf{Metrics:} We report PSNR, SSIM~\citep{ssim}, LPIPS~\citep{lpips}, rFID~\citep{fid}, face similarity score (F-Sim) against the ground-truth images (and videos) on TokBench~\cite{tokbench2025} (Table~\ref{tab:main}). During evaluation on TokBench images, we take the largest square edge, crop and resize to \twofivesix. In the video experiments, we also report rFVD~\citep{unterthiner2019accurategenerativemodelsvideo} to measure temporal consistency. We report on ImageNet-1k validation set for images and the HumanVid \citep{wang2024humanviddemystifyingtrainingdata} validation set in Appendix~\ref{sec:app-implementation}. We evaluate all videos at 416$\times$240. We emphasize that these metrics evaluate global, high-level quality rather than the subtle, fine-grained details that {\ourmethod} is explicitly designed to restore. 
\begin{figure}
    \centering
    \includegraphics[width=0.7\linewidth]{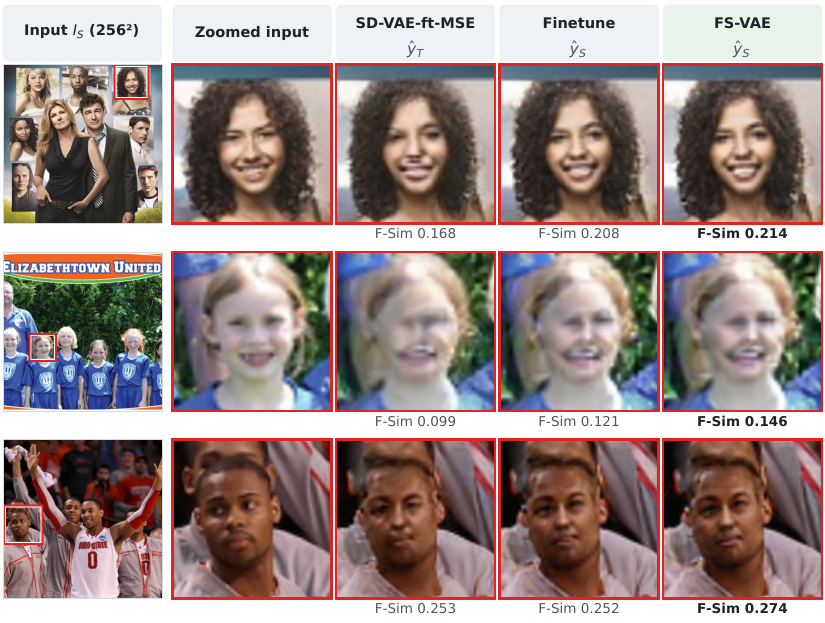}
    \caption{\small \textbf{Our results on LAION Face ~\citep{laion-face} at \twofivesix: } These images were not used in the training. Baseline: SD-VAE-ft-MSE~\citep{sdmse}, Finetuned: Baseline finetuned with $\mathcal{l}_1$, LPIPS and GAN loss on training data, \ourmethod: two variants where we introduce all the steerable pyramid bands at once and at 5 every epoch interval starting from finest band to the coarsest band Table \ref{tab:ablation-bands}. Notice how {\ourmethod} shows clear improvement over the baseline and the finetuned versions even on small faces, especially in retaining the fine-grained details like shape of the eye, around the mouth, and nose. }
    \label{fig:results-laion}
\vspace{-2.3em}
\end{figure}

\subsection{Results} \label{sec:main_results}
\begin{table}[t]
\caption{\small\textbf{Reconstruction quality on TokBench across image and video autoencoders.} Highlighted in green are {\ourmethod} while cream correspond to the baseline we train on. \emph{Italic}: best per latent-channel group; \textbf{bold}: best within each decoder-swap block (baseline, finetune, ours).} 
\label{tab:main}
\scriptsize
\begin{center}
\setlength{\tabcolsep}{4pt}
\setlength{\arrayrulewidth}{0.7pt}
\arrayrulecolor{rulegray}
\begin{tabular}{@{}l cccccc@{}}
\toprule
\rowcolor{hdrgray}
Tokenizer & PSNR\,$\uparrow$ & SSIM\,$\uparrow$ & LPIPS\,$\downarrow$ & rFID\,$\downarrow$ & rFVD\,$\downarrow$ & F-Sim\,$\uparrow$ \\
\midrule
\rowcolor{sectiontint}
\multicolumn{7}{@{}l}{\textbf{Image VAEs}} \\
\addlinespace[2pt]
\rowcolor{grouptint}
\multicolumn{7}{@{}l}{\textit{32-channel latent}} \\
\quad DC-AE \citep{chen2025deepcompressionautoencoderefficient} & 23.92 &  0.6884 & 0.1865  & 8.00 & -- & 0.3020 \\
\quad VA-VAE \citep{vavae2025} & 27.08 & 0.8090 & 0.1293 & 6.81 & -- & 0.5739 \\
\quad FLUX.2-VAE (klein-4B) \citep{bfl2026flux2klein} & \emph{31.45} & \emph{0.9066} & \emph{0.0936} & \emph{5.81} & -- & \emph{0.8569} \\
\addlinespace[3pt]
\rowcolor{grouptint}
\multicolumn{7}{@{}l}{\textit{16-channel latent}} \\
\quad SD-3.5-VAE \citep{sd35} & 30.39 & 0.8896 & 0.1017 & 6.26 & -- & 0.7983 \\
\quad FLUX.1-VAE (dev) \citep{bfl2024flux1dev} & \emph{31.40} & \emph{0.9079} & \emph{0.0941} & \emph{5.89} & -- & \emph{0.8470} \\
\addlinespace[3pt]
\rowcolor{grouptint}
\multicolumn{7}{@{}l}{\textit{4-channel latent}} \\
\quad SD-1.5-VAE \citep{rombach2022highresolution} & 25.11 & 0.7433 & 0.1664 & 7.64 & -- & 0.4288 \\
\quad EQ-VAE \citep{eqvae2025} & 25.22 & 0.7467 & 0.1638 & 7.56 & -- & 0.4268 \\
\addlinespace[3pt]
\rowcolor{teachertint}
\quad SDXL-VAE \citep{podell2024sdxl} & 26.53 & 0.7904 & 0.1471 & \emph{\textbf{7.10}} & -- & 0.5011 \\
\rowcolor{ourstint}
\quad $+$ \textbf{\ourmethod}, stage 1 & \emph{\textbf{26.78}} & \emph{\textbf{0.7981}} & 0.1467 & 8.37 & -- & \emph{\textbf{0.5116}} \\
\rowcolor{ourstint}
\quad $+$ \textbf{\ourmethod}, stage 1$+$2 & 26.76 & 0.7974 & \emph{\textbf{0.1456}} & 7.58 & -- & 0.5106 \\
\addlinespace[3pt]
\rowcolor{teachertint}
\quad SD-VAE-ft-MSE \citep{sdmse} & 26.15 & 0.7703 & 0.1536 & 7.86 & -- & 0.4542 \\
\quad $+$ finetune ($\lambda_{\mathrm{rec}}\,\mathcal{L}_{\mathrm{L1}} + \lambda_{\mathrm{lp}}\,\mathcal{L}_{\mathrm{LPIPS}} + \lambda_{\mathrm{gan}}\,\mathcal{L}_{\mathrm{GAN}}$) & 25.86 & 0.7672 & 0.1515 & \textbf{7.38} & -- & 0.4595 \\
\rowcolor{ourstint}
\quad $+$ \textbf{\ourmethod}, stage 1 & \textbf{26.36} & \textbf{0.7804} & 0.1525 & 9.04 & -- & \textbf{0.4729} \\
\rowcolor{ourstint}
\quad $+$ \textbf{\ourmethod}, stage 1$+$2 & 26.15 & 0.7760 & \textbf{0.1503} & 7.76 & -- & 0.4667 \\
\midrule
\rowcolor{sectiontint}
\multicolumn{7}{@{}l}{\textbf{Video VAEs}} \\
\addlinespace[2pt]
\rowcolor{grouptint}
\multicolumn{7}{@{}l}{\textit{32-channel latent}} \\
\quad WF-VAE-M \citep{wfvae2025} & \emph{30.30} & \emph{0.8950} & \emph{0.1319} & \emph{10.61} & \emph{11.50} & \emph{0.5201} \\
\addlinespace[3pt]
\rowcolor{grouptint}
\multicolumn{7}{@{}l}{\textit{16-channel latent}} \\
\quad Cosmos-Tokenizer \citep{cosmostokenizer2024} & 30.73 & 0.9055 & 0.1194 & 10.25 & 10.89 & 0.5349 \\
\quad CogVideoX-VAE \citep{yang2025cogvideoxtexttovideodiffusionmodels} & 30.63 & 0.9040 & 0.1266 & 11.32 & 11.99 & 0.5201 \\
\quad EasyAnimate-VAE v5.1 \citep{xu2026easyanimatehighperformancevideogeneration} & 30.27 & 0.8944 & 0.1238 & 10.31 & 10.53 & 0.5094 \\
\quad CV-VAE \citep{zhao2024cvvaecompatiblevideovae} & 29.97 & 0.8924 & 0.1354 & 12.28 & 12.06 & 0.4807 \\
\quad IV-VAE \citep{wu2024improvedvideovaelatent} & 30.87 & 0.9068 & 0.1158 & 9.88 & 9.20 & 0.5293 \\
\quad Reducio-VAE (T/2) \citep{tian2025reduciogenerating1kvideo} & 29.59 & 0.8795 & 0.1490 & 11.80 & 34.07 & 0.5518 \\
\addlinespace[3pt]
\rowcolor{teachertint}
\quad Wan~2.1 VAE \citep{wan2025wanopenadvancedlargescale} & 30.55 & \textbf{0.9056} & 0.1169 & \textbf{9.13} & \textbf{8.30} & 0.5215 \\
\rowcolor{ourstint}
\quad $+$ \textbf{\ourmethod}, stage 1 & \textbf{30.61} & 0.9050 & \textbf{0.1168} & 9.54 & 8.80 & \textbf{0.5219} \\
\addlinespace[3pt]
\rowcolor{teachertint}
\quad RefDecoder \citep{fan2026refdecoderenhancingvisualgeneration} & 30.53 & 0.9062 & 0.1203 & 10.37 & 10.68 & 0.5533 \\
\quad $+$ finetune ($\lambda_{\mathrm{rec}}\,\mathcal{L}_{\mathrm{L1}} + \lambda_{\mathrm{lp}}\,\mathcal{L}_{\mathrm{LPIPS}}$) & 30.99 & 0.9108 & 0.1151 & 9.70 & 9.65 & 0.5644 \\
\rowcolor{ourstint}
\quad $+$ \textbf{\ourmethod}, stage 1 & \emph{\textbf{31.13}} & \emph{\textbf{0.9130}} & \emph{\textbf{0.1121}} & \emph{\textbf{9.11}} & \emph{\textbf{8.11}} & \emph{\textbf{0.5684}} \\
\bottomrule
\vspace{-0.3in}
\end{tabular}
\end{center}
\end{table}
\begin{wraptable}{r}{0.6\textwidth}
\scriptsize
\vspace{-0.6in}
\caption{\small \textbf{Face similarity (F-Sim) by face size}, with the relative gain over the teacher for Stage 1 shown as a green subscript. }
\label{tab:fsim-facesize}
\setlength{\tabcolsep}{0.1pt} 
\begin{tabular}{@{} l c c c c @{}} 
\toprule
 & \multicolumn{4}{c}{\textbf{Face size (relative scale $s$)}} \\
\cmidrule(lr){2-5}
 & $s<0.1$ & $0.1\!-\!0.2$ & $0.2\!-\!0.3$ & $s>0.3$ \\
\rowcolor{groupbg}
{\color{grouptext}\emph{instances}} & {\color{grouptext}\emph{3{,}196}} & {\color{grouptext}\emph{6{,}429}} & {\color{grouptext}\emph{1{,}579}} & {\color{grouptext}\emph{1{,}513}} \\
\midrule
\rowcolor{teacherbg}
SD-VAE ft-MSE & 0.2090 & 0.2368 & 0.4054 & 0.7204 \\
\textbf{\ourmethod}, stage 1 & \gain{\textbf{0.2271}}{+8.7\%} & \gain{\textbf{0.2610}}{+10.2\%} & \gain{\textbf{0.4258}}{+5.0\%} & \gain{\textbf{0.7318}}{+1.6\%} \\
\bottomrule
\end{tabular}
\end{wraptable}
From Table~\ref{tab:main}, note that by matching the per-band energy of the {\fiveonetwo} teacher, Stage 1 (Sec.~\ref{sec:stage1}) restores high-frequency details missing from the {\twofivesix} baseline. This leads to clear improvements in PSNR, SSIM, and F-Sim (\textcolor{ForestGreen}{$+4.12\%$} (from $0.45 \rightarrow 0.47$ on TokBench~\citep{tokbench2025}). In Stage 2, the adversarial loss introduces a standard perception--distortion tradeoff~\citep{esser2021vqgan}, which leads to a slight dip in the pixel-level quality metrics, with an improvement of rFID. 
For video models, we apply only the Stage 1 objective (Sec.~\ref{sec:stage1}) to the decoder of the Wan~2.1 VAE.
On TokBench~\citep{tokbench2025} (Table~\ref{tab:main}) the finetuned decoder stays on par with the teacher, with PSNR ($30.55 \rightarrow 30.61$) and F-Sim slightly improved. 

To show that the objective generalizes beyond a single decoder, we also apply it on top of RefDecoder~\citep{fan2026refdecoderenhancingvisualgeneration}, a reference-conditioned Wan 2.1 VAE decoder, by adding the steerable pyramid term to its original training loss. We compare against RefDecoder fine-tuned on the same data with its original loss only, so the pyramid term is the only difference between the two models. With the pyramid term, PSNR, SSIM, LPIPS, rFID and rFVD all improve on TokBench (rFID $9.70 \rightarrow 9.11$, rFVD $9.65 \rightarrow 8.11$), and F-Sim improves from $0.5644$ to $0.5684$ (+0.7\%) over the same-data fine-tune (+2.73\% over the released RefDecoder).

This model gives the best PSNR, SSIM, LPIPS, rFID and F-Sim among all 16-channel video VAEs we evaluate on TokBench. The same trend holds on the validation split (Table~\ref{tab:main_val}): LPIPS, rFID and rFVD improve ($3.84 \rightarrow 3.40$), while PSNR stays close to the fine-tuned RefDecoder ($34.69$ vs.\ $34.77$). Unlike in the image setting, video reconstructions do not exhibit high-frequency checkerboard artifacts, likely due to Wan 2.1's 16-channel latent space and higher input resolutions. Consequently, we omit Stage 2 adversarial post-tuning for video models and report Stage 1 results.
\begin{wrapfigure}{r}{0.45\linewidth}
    \centering
    \includegraphics[width=\linewidth]{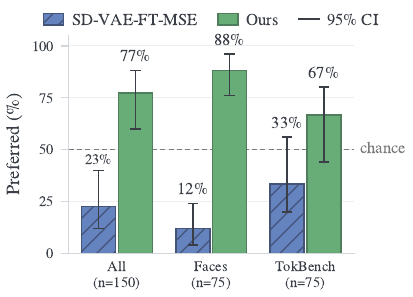}
    \vspace{-0.3in}
    \caption{\small \textbf{User study:} {\ourmethod} vs.\ the baseline~\citep{sdmse}, 3 raters $\times$ 50 images.}
    \label{fig:user-study}
\end{wrapfigure}

\noindent \textbf{Performance Across Face Sizes:} 
We evaluate {\ourmethod} across face scales $s = \max(w,h)/256$, defined following TokBench as the longer bounding box side relative to the cropped image dimension. Instances are categorized into TokBench bins: $<0.1$, $[0.1,0.2)$, $[0.2,0.3)$, and $[0.3,1.0]$. As shown in Table~\ref{tab:fsim-facesize}, substantial gains occur on small faces, i.e., for $s < 0.2$ : \textcolor{ForestGreen}{$+8.7\%$} and \textcolor{ForestGreen}{$+10.2\%$}. These improvements taper off as face scale increases, demonstrating that while the baseline effectively reconstructs prominent faces, {\ourmethod} successfully addresses its weakness on small-scale facial features.

\noindent \textbf{User study:} To fully understand the subtle, fine-grained details that {\ourmethod} is explicitly designed to restore, we conduct a user study. Three participants performed pairwise preference evaluations on $50$ image pairs from LAION-Face~\citep{laion-face} and TokBench~\citep{tokbench2025}. Reconstructions from the baseline~\citep{sdmse} and \ourmethod{} were displayed side-by-side in a randomized order and position, with human subjects selecting the image exhibiting more realistic fine detail. As shown in Fig.~\ref{fig:user-study}, \textcolor{ForestGreen}{\ourmethod{} was preferred in $77\%$ of overall comparisons}, receiving $88\%$ preference on LAION-Face and $67\%$ on TokBench.

\providecommand{\cmark}{\ensuremath{\checkmark}}
\providecommand{\xmark}{\ensuremath{\times}}

\subsection{Analysis}
\providecolor{oursrow}{gray}{0.92}
\begin{table}[t]
\centering
\scriptsize
\setlength{\tabcolsep}{2.5pt}
\renewcommand{\arraystretch}{0.95}
\caption{\textbf{Where the gains come from.} Stage 1 on SD-VAE-ft-MSE, TokBench at $256^2$. We vary the target of the pixel losses ($\mathcal{L}_{\text{L1}} + \mathcal{L}_{\text{LPIPS}}$) and of the steerable-pyramid loss ($\mathcal{L}_{\text{dist}}$): the $256^2$ input $I_S$, the $512^2$ ground truth $I_G$, or the $512^2$ teacher reconstruction $\hat{y}_T$.}
\label{tab:ablation_source}
\begin{tabular}{lcccccccc}
\toprule
Method & $\mathcal{L}_{\text{L1}} + \mathcal{L}_{\text{LPIPS}}$ target & $\mathcal{L}_{\text{dist}}$ target & PSNR$\uparrow$ & SSIM$\uparrow$ & LPIPS$\downarrow$ & rFID$\downarrow$ & F-Sim$\uparrow$ \\
\midrule
Pixel distillation & $\hat{y}_T$ ($512^2$) & \xmark & 26.10 & 0.7692 & 0.1727 & 12.07 & 0.4662 \\
Pixel distillation & $I_G$ ($512^2$) & \xmark & 25.94 & 0.7656 & 0.1739 & 11.93 & 0.4674 \\
\midrule
Frequency supervision & $I_S$ ($256^2$) & $I_S$ ($256^2$) & \textbf{26.57} & \textbf{0.7827} & \textbf{0.1515} & 9.13 & 0.4709 \\
Cross-resolution frequency supervision & $I_S$ ($256^2$) & $I_G$ ($512^2$) & 26.18 & 0.7766 & 0.1519 & \textbf{8.58} & 0.4669 \\
\midrule
\rowcolor{oursrow}
{\ourmethod}, stage 1 & $I_S$ ($256^2$) & $\hat{y}_T$ ($512^2$) & 26.36 & 0.7804 & 0.1525 & 9.04 & \textbf{0.4729} \\
\bottomrule
\end{tabular}
\vspace{-1.5em}
\end{table}

\paragraph{Where Do the Gains Come From?}
\label{sec:ablation_source}
{\ourmethod} combines two design choices: a frequency-aware distillation loss and a higher-resolution target. Table~\ref{tab:ablation_source} isolates the contribution of each.

\textit{Higher-resolution target alone.} We replace $\mathcal{L}_{\text{dist}}$ with pixel-level distillation, applying $\mathcal{L}_{\text{L1}}$ and $\mathcal{L}_{\text{LPIPS}}$ against a \fiveonetwo{} target, using either the teacher reconstruction $\hat{y}_T$ or the ground truth. In both cases, F-Sim is lower, rFID worsens by about 3 points ($12.07$ vs.\ $9.04$), and fine details are not well reconstructed, with visible distortions around the eyes and mouth (Figure~\ref{fig:ablation_visuals_more}). Higher-resolution supervision alone is therefore insufficient and explicitly targeting frequency bands is critical for preserving fine-grained details.

\textit{Frequency loss alone.} We keep $\mathcal{L}_{\text{dist}}$ but change its target. With the \twofivesix{} ground truth, pixel metrics improve slightly, but the reconstruction is severely blurred and F-Sim drops. With the \fiveonetwo{} ground truth, rFID improves but F-Sim drops further. Only the \fiveonetwo{} teacher $\hat{y}_T$, as in {\ourmethod}, achieves the highest F-Sim and restores the most detail. The two design choices are complementary, and their combination achieves the strongest identity preservation (Figure~\ref{fig:ablation_visuals_more}).

\paragraph{Does Better Reconstruction Improve Generation?}
\label{sec:downstream}

\begin{table}[t]
\centering
\scriptsize
\setlength{\tabcolsep}{2.5pt}
\renewcommand{\arraystretch}{0.95}
\begin{minipage}[t]{0.36\linewidth}
\caption{\textbf{ImageNet generation} with DiT-XL/2~\citep{dit}. Stage 2 data in brackets.}
\label{tab:downstream}
\end{minipage}\hfill
\begin{minipage}[t]{0.60\linewidth}
\caption{\textbf{Small faces in generated images.} Faces detected by SCRFD-10G~\citep{guo}, by size; gain over the baseline in green.}
\label{tab:faces}
\end{minipage}
\par
\begin{minipage}[t]{0.36\linewidth}
\centering
\begin{tabular}[t]{lccc}
\toprule
 & \multicolumn{3}{c}{\textbf{Generation quality}} \\
\cmidrule(lr){2-4}
Decoder & gFID$\downarrow$ & gsFID$\downarrow$ & IS$\uparrow$ \\
\midrule
Baseline & 2.445 & 5.16 & 268.5 \\
{\ourmethod} (100K) & 2.510 & 5.00 & 270.5 \\
{\ourmethod} (1M) & \textbf{2.298} & \textbf{4.42} & \textbf{274.8} \\
\bottomrule
\end{tabular}
\end{minipage}\hfill
\begin{minipage}[t]{0.60\linewidth}
\centering
\begin{tabular}[t]{lcccc}
\toprule
 & \multicolumn{2}{c}{\textbf{SD1.5}} & \multicolumn{2}{c}{\textbf{DiT-XL/2}} \\
\cmidrule(lr){2-3}\cmidrule(lr){4-5}
Decoder & 10--16\,px$\uparrow$ & 16--24\,px$\uparrow$ & 10--16\,px$\uparrow$ & 16--24\,px$\uparrow$ \\
\midrule
Baseline & 908 & 1132 & 24 & 43 \\
{\ourmethod} & \textbf{1430} & \textbf{1218} & \textbf{40} & \textbf{59} \\[-2pt]
 & {\tiny\textcolor{ForestGreen}{+57.5\%}} & {\tiny\textcolor{ForestGreen}{+7.6\%}} & {\tiny\textcolor{ForestGreen}{+66.7\%}} & {\tiny\textcolor{ForestGreen}{+37.2\%}} \\
\bottomrule
\end{tabular}
\end{minipage}
\vspace{-2.0em}
\end{table}

{\ourmethod} keeps the latent unchanged, so it can be used with pretrained diffusion models without retraining. We replace only the SD-VAE-ft-MSE decoder (the baseline) and decode the same latents with both decoders.

\textit{Image generation.} On ImageNet with DiT-XL/2 (Table~\ref{tab:downstream}), {\ourmethod} with Stage 2 trained on 100K images keeps gFID comparable and improves gsFID and Inception Score. With extended Stage 2 training on 1M images, all three metrics improve. The larger gain in gsFID suggests that {\ourmethod} mainly improves spatial detail (Figure~\ref{fig:diffusion}).

\textit{Small faces in generated images.} Small faces lose the most detail at low resolution. We generate 512 SD1.5~\citep{rombach2022highresolution} images from 16 crowded-scene prompts (e.g., weddings and concerts) and 726 DiT-XL/2 images from human-related ImageNet classes, and count the faces detected by SCRFD-10G~\citep{guo}. A face is detected only if its features are reconstructed well, so a higher count means more faces with recognizable detail. {\ourmethod} detects \textcolor{ForestGreen}{$57.5\%$} more of the smallest faces (10--16\,px) for SD1.5 and \textcolor{ForestGreen}{$66.7\%$} more for DiT-XL/2 (Table~\ref{tab:faces}), with the largest gains on the smallest faces, as in our reconstruction results (Table~\ref{tab:fsim-facesize}).

\textit{Video editing.} We applying our objective to RefDecoder~\citep{fan2026refdecoderenhancingvisualgeneration} and perform SDEdit~\citep{meng2021sdedit} on videos from HumanVid~\citep{wang2024humanviddemystifyingtrainingdata} and TokBench~\citep{tokbench2025} at editing strengths $0.3$, $0.5$, and $0.7$, decoding the same edited latents with the released RefDecoder checkpoint and with {\ourmethod}. As shown in Table~\ref{tab:video_editing}, {\ourmethod} consistently improves PSNR by $+0.11$--$0.21$\,dB and LPIPS at every editing strength on both datasets. It also reduces temporal flicker, and this gain grows with the editing strength: at strength $0.7$, flicker drops by $10\%$ on HumanVid ($3.83 \rightarrow 3.46$) and by $19\%$ on TokBench ($4.64 \rightarrow 3.77$). Full results are provided in Appendix~\ref{app:gen_examples}.

\section{Conclusion}
In this work, we demonstrate that information loss in low-resolution VAEs is non-uniformly distributed across the frequency spectrum. In particular, 4-channel VAEs exhibit localized degradation primarily within mid-to-high frequency steerable pyramid subbands. Leveraging this insight, we design a frequency-targeted self-distillation loss that transfers high-frequency details from a high-resolution teacher model. By fine-tuning solely the decoder, {\ourmethod} preserves full compatibility with downstream diffusion pipelines. Empirically, {\ourmethod} significantly enhances facial identity preservation across varying scale ranges, particularly on small faces, where conventional VAEs systematically fail. Furthermore, applied to RefDecoder, {\ourmethod} achieves the lowest rFVD ($8.11$, compared with $9.65$ for the same-data fine-tuning), demonstrating improved temporal consistency and identity stability over time.

\noindent\textbf{Limitations and Future Work:} Our findings highlight a broader need for specialized evaluation tools: while metrics like F-Sim effectively measure facial identity preservation, they inevitably inherit the domain-specific biases of their underlying feature extractors. Developing metrics that assess localized, fine-grained frequency discrepancies directly will be crucial for diagnosing subtle, yet crucial reconstruction artifacts in future generative modeling research. We also plan to extend {\ourmethod} to additional domains where VAE reconstruction degradation particularly impact high-frequency information, such as fine text rendering and complex fabric textures, as well as higher-capacity 16- and 32-channel architectures.

\subsubsection*{Acknowledgments}
The authors acknowledge the National Artificial Intelligence Research Resource (NAIRR) Pilot, the AI Alliance, and resources from IBM, Red Hat, and the Mass Open Cloud for contributing to this research result. This work was also granted access to the HPC resources of IDRIS under the allocations 2025-A0191016617, 2025-AD011016617R1, 2025-AD011016643, and 2026-AD011016643R1 made by GENCI.

\appendix
\bibliographystyle{iclr2027_conference}
\bibliography{iclr2027_conference}

@String(CVPR= {IEEE Conf. Comput. Vis. Pattern Recog.})

@String(ICCV= {Int. Conf. Comput. Vis.})

@String(ECCV= {Eur. Conf. Comput. Vis.})

@String(ICASSP= {ICASSP})

@String(CVPR  = {CVPR})

@String(ICCV  = {ICCV})

@String(ECCV  = {ECCV})

@inproceedings{rombach2022highresolution,
  title     = {High-Resolution Image Synthesis with Latent Diffusion Models},
  author    = {Rombach, Robin and Blattmann, Andreas and Lorenz, Dominik and Esser, Patrick and Ommer, Bj{\"o}rn},
  booktitle = {Proceedings of the IEEE/CVF Conference on Computer Vision and Pattern Recognition (CVPR)},
  pages     = {10684--10695},
  year      = {2022}
}

@inproceedings{
podell2024sdxl,
title={{SDXL}: Improving Latent Diffusion Models for High-Resolution Image Synthesis},
author={Dustin Podell and Zion English and Kyle Lacey and Andreas Blattmann and Tim Dockhorn and Jonas M{\"u}ller and Joe Penna and Robin Rombach},
booktitle={The Twelfth International Conference on Learning Representations},
year={2024},
url={https://openreview.net/forum?id=di52zR8xgf}
}

@inproceedings{esser2024scaling,
  title     = {Scaling Rectified Flow Transformers for High-Resolution Image Synthesis},
  author    = {Esser, Patrick and Kulal, Sumith and Blattmann, Andreas and Entezari, Rahim and M{\"u}ller, Jonas and Saini, Harry and Levi, Yam and Lorenz, Dominik and Sauer, Axel and Boesel, Frederic and Podell, Dustin and Dockhorn, Tim and English, Zion and Lacey, Kyle and Goodwin, Alex and Marek, Yannik and Rombach, Robin},
  booktitle = {Proceedings of the 41st International Conference on Machine Learning (ICML)},
  year      = {2024},
  note      = {arXiv:2403.03206}
}

@INPROCEEDINGS {esser2021vqgan,
author = { Esser, Patrick and Rombach, Robin and Ommer, Bjorn },
booktitle = { 2021 IEEE/CVF Conference on Computer Vision and Pattern Recognition (CVPR) },
title = {{ Taming Transformers for High-Resolution Image Synthesis }},
year = {2021},
volume = {},
ISSN = {},
pages = {12868-12878},
doi = {10.1109/CVPR46437.2021.01268},
url = {https://doi.ieeecomputersociety.org/10.1109/CVPR46437.2021.01268},
publisher = {IEEE Computer Society},
address = {Los Alamitos, CA, USA},
month =Jun}

@misc{flux2024,
  title        = {{FLUX}},
  author       = {{Black Forest Labs}},
  year         = {2024},
  howpublished = {\url{https://github.com/black-forest-labs/flux}}
}

@InProceedings{vavae2025,
    author    = {Yao, Jingfeng and Yang, Bin and Wang, Xinggang},
    title     = {Reconstruction vs. Generation: Taming Optimization Dilemma in Latent Diffusion Models},
    booktitle = {Proceedings of the IEEE/CVF Conference on Computer Vision and Pattern Recognition (CVPR)},
    month     = {June},
    year      = {2025},
    pages     = {15703-15712}
}

@inproceedings{
rae2025,
title={Diffusion Transformers with Representation Autoencoders},
author={Boyang Zheng and Nanye Ma and Shengbang Tong and Saining Xie},
booktitle={The Fourteenth International Conference on Learning Representations},
year={2026},
url={https://openreview.net/forum?id=0u1LigJaab}
}

@inproceedings{
aligntok2026,
title={Aligning Visual Foundation Encoders to Tokenizers for Diffusion Models},
author={Bowei Chen and Sai Bi and Hao Tan and He Zhang and Tianyuan Zhang and Zhengqi Li and Yuanjun Xiong and Jianming Zhang and Kai Zhang},
booktitle={The Fourteenth International Conference on Learning Representations},
year={2026},
url={https://openreview.net/forum?id=ajnBafpqmE}
}

@InProceedings{repae2025,
    author    = {Leng, Xingjian and Singh, Jaskirat and Hou, Yunzhong and Xing, Zhenchang and Xie, Saining and Zheng, Liang},
    title     = {REPA-E: Unlocking VAE for End-to-End Tuning of Latent Diffusion Transformers},
    booktitle = {Proceedings of the IEEE/CVF International Conference on Computer Vision (ICCV)},
    month     = {October},
    year      = {2025},
    pages     = {18262-18272}
}

@InProceedings{eqvae2025,
  title = 	 {{EQ}-{VAE}: Equivariance Regularized Latent Space for Improved Generative Image Modeling},
  author =       {Kouzelis, Theodoros and Kakogeorgiou, Ioannis and Gidaris, Spyros and Komodakis, Nikos},
  booktitle = 	 {Proceedings of the 42nd International Conference on Machine Learning},
  pages = 	 {31648--31666},
  year = 	 {2025},
  editor = 	 {Singh, Aarti and Fazel, Maryam and Hsu, Daniel and Lacoste-Julien, Simon and Berkenkamp, Felix and Maharaj, Tegan and Wagstaff, Kiri and Zhu, Jerry},
  volume = 	 {267},
  series = 	 {Proceedings of Machine Learning Research},
  month = 	 {13--19 Jul},
  publisher =    {PMLR},
  url = 	 {https://proceedings.mlr.press/v267/kouzelis25a.html}
}

@InProceedings{davae2026,
    author    = {Cai, Xin and You, Zhiyuan and Zhang, Zhoutong and Xue, Tianfan},
    title     = {DA-VAE: Plug-in Latent Compression for Diffusion via Detail Alignment},
    booktitle = {Proceedings of the IEEE/CVF Conference on Computer Vision and Pattern Recognition (CVPR)},
    month     = {June},
    year      = {2026},
    pages     = {18703-18713}
}

@InProceedings{srvae2025,
  title = 	 {Improving the Diffusability of Autoencoders},
  author =       {Skorokhodov, Ivan and Girish, Sharath and Hu, Benran and Menapace, Willi and Li, Yanyu and Abdal, Rameen and Tulyakov, Sergey and Siarohin, Aliaksandr},
  booktitle = 	 {Proceedings of the 42nd International Conference on Machine Learning},
  pages = 	 {55876--55905},
  year = 	 {2025},
  editor = 	 {Singh, Aarti and Fazel, Maryam and Hsu, Daniel and Lacoste-Julien, Simon and Berkenkamp, Felix and Maharaj, Tegan and Wagstaff, Kiri and Zhu, Jerry},
  volume = 	 {267},
  series = 	 {Proceedings of Machine Learning Research},
  month = 	 {13--19 Jul},
  publisher =    {PMLR},
  url = 	 {https://proceedings.mlr.press/v267/skorokhodov25a.html}
}

@InProceedings{Lai_2026_CVPR,
    author    = {Lai, Bolin and Wang, XuDong and Rambhatla, Saketh and Rehg, James M. and Kira, Zsolt and Girdhar, Rohit and Misra, Ishan},
    title     = {Toward Diffusible High-Dimensional Latent Spaces: A Frequency Perspective},
    booktitle = {Proceedings of the IEEE/CVF Conference on Computer Vision and Pattern Recognition (CVPR)},
    month     = {June},
    year      = {2026},
    pages     = {43450-43460}
}

@inproceedings{litevae2024,
 author = {Sadat, Seyedmorteza and Buhmann, Jakob and Bradley, Derek and Hilliges, Otmar and Weber, Romann M.},
 booktitle = {Advances in Neural Information Processing Systems},
 doi = {10.52202/079017-0128},
 editor = {A. Globerson and L. Mackey and D. Belgrave and A. Fan and U. Paquet and J. Tomczak and C. Zhang},
 pages = {3907--3936},
 publisher = {Curran Associates, Inc.},
 title = {LiteVAE: Lightweight and Efficient Variational Autoencoders for Latent Diffusion Models},
 url = {https://proceedings.neurips.cc/paper_files/paper/2024/file/0735ab358bf9bf0f30af6c871b666ec8-Paper-Conference.pdf},
 volume = {37},
 year = {2024}
}

@InProceedings{favae,
author="Medi, Tejaswini
and Wang, Hsien-Yi
and Rampini, Arianna
and Keuper, Margret",
editor="Favaro, Paolo
and Kukelova, Zuzana
and Maki, Atsuto
and Rohrbach, Anna
and Schindler, Konrad
and Tombari, Federico",
title="Decoupling High and Low Frequencies for Faithful Image Generation with Fine Details",
booktitle="Computer Vision -- ECCV 2026",
year="2026",
publisher="Springer Nature Switzerland",
address="Cham",
pages="119--138"
}

@misc{ning2026spectrum,
      title={Spectrum Matching: a Unified Perspective for Superior Diffusability in Latent Diffusion}, 
      author={Mang Ning and Mingxiao Li and Le Zhang and Lanmiao Liu and Matthew B. Blaschko and Albert Ali Salah and Itir Onal Ertugrul},
      year={2026},
      eprint={2603.14645},
      archivePrefix={arXiv},
      primaryClass={cs.CV},
      url={https://arxiv.org/abs/2603.14645}, 
}

@InProceedings{ffl2021,
    author    = {Jiang, Liming and Dai, Bo and Wu, Wayne and Loy, Chen Change},
    title     = {Focal Frequency Loss for Image Reconstruction and Synthesis},
    booktitle = {Proceedings of the IEEE/CVF International Conference on Computer Vision (ICCV)},
    month     = {October},
    year      = {2021},
    pages     = {13919-13929}
}

@INPROCEEDINGS{frequencyVAE,
  author={Björk, Sara and Myhre, Jonas Nordhaug and Haugland Johansen, Thomas},
  booktitle={ICASSP 2022 - 2022 IEEE International Conference on Acoustics, Speech and Signal Processing (ICASSP)}, 
  title={Simpler is Better: Spectral Regularization and Up-Sampling Techniques for Variational Autoencoders}, 
  year={2022},
  volume={},
  number={},
  pages={3778-3782},
  doi={10.1109/ICASSP43922.2022.9746027}}

@InProceedings{lin2023,
    author    = {Lin, Xinmiao and Li, Yikang and Hsiao, Jenhao and Ho, Chiuman and Kong, Yu},
    title     = {Catch Missing Details: Image Reconstruction With Frequency Augmented Variational Autoencoder},
    booktitle = {Proceedings of the IEEE/CVF Conference on Computer Vision and Pattern Recognition (CVPR)},
    month     = {June},
    year      = {2023},
    pages     = {1736-1745}
}

@misc{kiruluta2025waveletbasedvariationalautoencodershighresolution,
      title={Wavelet-based Variational Autoencoders for High-Resolution Image Generation}, 
      author={Andrew Kiruluta},
      year={2025},
      eprint={2504.13214},
      archivePrefix={arXiv},
      primaryClass={cs.CV},
      url={https://arxiv.org/abs/2504.13214}, 
}

@InProceedings{wfvae2025,
    author    = {Li, Zongjian and Lin, Bin and Ye, Yang and Chen, Liuhan and Cheng, Xinhua and Yuan, Shenghai and Yuan, Li},
    title     = {WF-VAE: Enhancing Video VAE by Wavelet-Driven Energy Flow for Latent Video Diffusion Model},
    booktitle = {Proceedings of the IEEE/CVF Conference on Computer Vision and Pattern Recognition (CVPR)},
    month     = {June},
    year      = {2025},
    pages     = {17778-17788}
}

@misc{tokbench2025,
      title={TokBench: Evaluating Your Visual Tokenizer before Visual Generation}, 
      author={Junfeng Wu and Dongliang Luo and Weizhi Zhao and Zhihao Xie and Yuanhao Wang and Junyi Li and Xudong Xie and Yuliang Liu and Xiang Bai},
      year={2025},
      eprint={2505.18142},
      archivePrefix={arXiv},
      primaryClass={cs.CV},
      url={https://arxiv.org/abs/2505.18142}, 
}

@misc{sd35,
  title        = {Introducing Stable Diffusion 3.5},
  author       = {{Stability AI}},
  year         = {2024},
  month        = {October},
  howpublished = {\url{https://stability.ai/news-updates/introducing-stable-diffusion-3-5}},
  note         = {Accessed: 2026-09-18}
}

@misc{fluxcontext,
      title={FLUX.1 Kontext: Flow Matching for In-Context Image Generation and Editing in Latent Space}, 
      author={Black Forest Labs and Stephen Batifol and Andreas Blattmann and Frederic Boesel and Saksham Consul and Cyril Diagne and Tim Dockhorn and Jack English and Zion English and Patrick Esser and Sumith Kulal and Kyle Lacey and Yam Levi and Cheng Li and Dominik Lorenz and Jonas Müller and Dustin Podell and Robin Rombach and Harry Saini and Axel Sauer and Luke Smith},
      year={2025},
      eprint={2506.15742},
      archivePrefix={arXiv},
      primaryClass={cs.GR},
      url={https://arxiv.org/abs/2506.15742}, 
}

@INPROCEEDINGS{steerable,
  author={Simoncelli, E.P. and Freeman, W.T.},
  booktitle={Proceedings., International Conference on Image Processing}, 
  title={The steerable pyramid: a flexible architecture for multi-scale derivative computation}, 
  year={1995},
  volume={3},
  number={},
  pages={444-447 vol.3},
  doi={10.1109/ICIP.1995.537667}}

@article{portilla2000texture,
  title     = {A Parametric Texture Model Based on Joint Statistics of Complex Wavelet Coefficients},
  author    = {Portilla, Javier and Simoncelli, Eero P.},
  journal   = {International Journal of Computer Vision},
  volume    = {40},
  number    = {1},
  pages     = {49--70},
  year      = {2000},
  publisher = {Springer},
  doi       = {10.1023/A:1026553619983}
}

@ARTICLE{119725,
  author={Simoncelli, E.P. and Freeman, W.T. and Adelson, E.H. and Heeger, D.J.},
  journal={IEEE Transactions on Information Theory}, 
  title={Shiftable multiscale transforms}, 
  year={1992},
  volume={38},
  number={2},
  pages={587-607},
  doi={10.1109/18.119725}}

@ARTICLE{93808,
  author={Freeman, W.T. and Adelson, E.H.},
  journal={IEEE Transactions on Pattern Analysis and Machine Intelligence}, 
  title={The design and use of steerable filters}, 
  year={1991},
  volume={13},
  number={9},
  pages={891-906},
  doi={10.1109/34.93808}
  }

@InProceedings{lpips,
author = {Zhang, Richard and Isola, Phillip and Efros, Alexei A. and Shechtman, Eli and Wang, Oliver},
title = {The Unreasonable Effectiveness of Deep Features as a Perceptual Metric},
booktitle = {Proceedings of the IEEE Conference on Computer Vision and Pattern Recognition (CVPR)},
month = {June},
year = {2018}
}

@InProceedings{pix2pix,
author = {Isola, Phillip and Zhu, Jun-Yan and Zhou, Tinghui and Efros, Alexei A.},
title = {Image-To-Image Translation With Conditional Adversarial Networks},
booktitle = {Proceedings of the IEEE Conference on Computer Vision and Pattern Recognition (CVPR)},
month = {July},
year = {2017}
}

@inproceedings{
patching1,
title={Towards Automated Circuit Discovery for Mechanistic Interpretability},
author={Arthur Conmy and Augustine N. Mavor-Parker and Aengus Lynch and Stefan Heimersheim and Adri{\`a} Garriga-Alonso},
booktitle={Thirty-seventh Conference on Neural Information Processing Systems},
year={2023},
url={https://openreview.net/forum?id=89ia77nZ8u}
}

@misc{patching2,
      title={How to use and interpret activation patching}, 
      author={Stefan Heimersheim and Neel Nanda},
      year={2024},
      eprint={2404.15255},
      archivePrefix={arXiv},
      primaryClass={cs.LG},
      url={https://arxiv.org/abs/2404.15255}, 
}

@inproceedings{tang2023daam,
    title = "What the {DAAM}: Interpreting Stable Diffusion Using Cross Attention",
    author = "Tang, Raphael  and
      Liu, Linqing  and
      Pandey, Akshat  and
      Jiang, Zhiying  and
      Yang, Gefei  and
      Kumar, Karun  and
      Stenetorp, Pontus  and
      Lin, Jimmy  and
      Ture, Ferhan",
    editor = "Rogers, Anna  and
      Boyd-Graber, Jordan  and
      Okazaki, Naoaki",
    booktitle = "Proceedings of the 61st Annual Meeting of the Association for Computational Linguistics (Volume 1: Long Papers)",
    month = jul,
    year = "2023",
    address = "Toronto, Canada",
    publisher = "Association for Computational Linguistics",
    url = "https://aclanthology.org/2023.acl-long.310/",
    doi = "10.18653/v1/2023.acl-long.310",
    pages = "5644--5659",
}

@InProceedings{Gandikota_2024_WACV,
    author    = {Gandikota, Rohit and Orgad, Hadas and Belinkov, Yonatan and Materzy\'nska, Joanna and Bau, David},
    title     = {Unified Concept Editing in Diffusion Models},
    booktitle = {Proceedings of the IEEE/CVF Winter Conference on Applications of Computer Vision (WACV)},
    month     = {January},
    year      = {2024},
    pages     = {5111-5120}
}

@InProceedings{laion-face,
    author    = {Zheng, Yinglin and Yang, Hao and Zhang, Ting and Bao, Jianmin and Chen, Dongdong and Huang, Yangyu and Yuan, Lu and Chen, Dong and Zeng, Ming and Wen, Fang},
    title     = {General Facial Representation Learning in a Visual-Linguistic Manner},
    booktitle = {Proceedings of the IEEE/CVF Conference on Computer Vision and Pattern Recognition (CVPR)},
    month     = {June},
    year      = {2022},
    pages     = {18697-18709}
}

@inproceedings{fid,
 author = {Heusel, Martin and Ramsauer, Hubert and Unterthiner, Thomas and Nessler, Bernhard and Hochreiter, Sepp},
 booktitle = {Advances in Neural Information Processing Systems},
 editor = {I. Guyon and U. Von Luxburg and S. Bengio and H. Wallach and R. Fergus and S. Vishwanathan and R. Garnett},
 pages = {},
 publisher = {Curran Associates, Inc.},
 title = {GANs Trained by a Two Time-Scale Update Rule Converge to a Local Nash Equilibrium},
 url = {https://proceedings.neurips.cc/paper_files/paper/2017/file/8a1d694707eb0fefe65871369074926d-Paper.pdf},
 volume = {30},
 year = {2017}
}

@INPROCEEDINGS{imagenet,
  author={Deng, Jia and Dong, Wei and Socher, Richard and Li, Li-Jia and Kai Li and Li Fei-Fei},
  booktitle={2009 IEEE Conference on Computer Vision and Pattern Recognition}, 
  title={ImageNet: A large-scale hierarchical image database}, 
  year={2009},
  volume={},
  number={},
  pages={248-255},
  doi={10.1109/CVPR.2009.5206848}}

@ARTICLE{ssim,
  author={Zhou Wang and Bovik, A.C. and Sheikh, H.R. and Simoncelli, E.P.},
  journal={IEEE Transactions on Image Processing}, 
  title={Image quality assessment: from error visibility to structural similarity}, 
  year={2004},
  volume={13},
  number={4},
  pages={600-612},
  doi={10.1109/TIP.2003.819861}}

@InProceedings{dit,
    author    = {Peebles, William and Xie, Saining},
    title     = {Scalable Diffusion Models with Transformers},
    booktitle = {Proceedings of the IEEE/CVF International Conference on Computer Vision (ICCV)},
    month     = {October},
    year      = {2023},
    pages     = {4195-4205}
}

@misc{sdmse,
  author       = {{Stability AI}},
  title        = {sd-vae-ft-mse: Fine-tuned VAE Decoder for Stable Diffusion},
  year         = {2022},
  publisher    = {Hugging Face},
  howpublished = {\url{https://huggingface.co/stabilityai/sd-vae-ft-mse}}
}

@misc{wang2024humanviddemystifyingtrainingdata,
      title={HumanVid: Demystifying Training Data for Camera-controllable Human Image Animation}, 
      author={Zhenzhi Wang and Yixuan Li and Yanhong Zeng and Youqing Fang and Yuwei Guo and Wenran Liu and Jing Tan and Kai Chen and Tianfan Xue and Bo Dai and Dahua Lin},
      year={2024},
      eprint={2407.17438},
      archivePrefix={arXiv},
      primaryClass={cs.CV},
      url={https://arxiv.org/abs/2407.17438}, 
}

@article{Jocher_Ultralytics_YOLO26_Unified_2026,
  title={Ultralytics YOLO26: unified real-time end-to-end vision models},
  author={Jocher, Glenn and Qiu, Jing and Liu, Mengyu and Lyu, Shuai and Akyon, Fatih Cagatay and Kalfaoglu, Muhammet Esat},
  journal={arXiv preprint arXiv:2606.03748},
  year={2026}
}

@misc{wan2025wanopenadvancedlargescale,
      title={Wan: Open and Advanced Large-Scale Video Generative Models}, 
      author={Team Wan and Ang Wang and Baole Ai and Bin Wen and Chaojie Mao and Chen-Wei Xie and Di Chen and Feiwu Yu and Haiming Zhao and Jianxiao Yang and Jianyuan Zeng and Jiayu Wang and Jingfeng Zhang and Jingren Zhou and Jinkai Wang and Jixuan Chen and Kai Zhu and Kang Zhao and Keyu Yan and Lianghua Huang and Mengyang Feng and Ningyi Zhang and Pandeng Li and Pingyu Wu and Ruihang Chu and Ruili Feng and Shiwei Zhang and Siyang Sun and Tao Fang and Tianxing Wang and Tianyi Gui and Tingyu Weng and Tong Shen and Wei Lin and Wei Wang and Wei Wang and Wenmeng Zhou and Wente Wang and Wenting Shen and Wenyuan Yu and Xianzhong Shi and Xiaoming Huang and Xin Xu and Yan Kou and Yangyu Lv and Yifei Li and Yijing Liu and Yiming Wang and Yingya Zhang and Yitong Huang and Yong Li and You Wu and Yu Liu and Yulin Pan and Yun Zheng and Yuntao Hong and Yupeng Shi and Yutong Feng and Zeyinzi Jiang and Zhen Han and Zhi-Fan Wu and Ziyu Liu},
      year={2025},
      eprint={2503.20314},
      archivePrefix={arXiv},
      primaryClass={cs.CV},
      url={https://arxiv.org/abs/2503.20314}, 
}

@misc{unterthiner2019accurategenerativemodelsvideo,
      title={Towards Accurate Generative Models of Video: A New Metric \& Challenges}, 
      author={Thomas Unterthiner and Sjoerd van Steenkiste and Karol Kurach and Raphael Marinier and Marcin Michalski and Sylvain Gelly},
      year={2019},
      eprint={1812.01717},
      archivePrefix={arXiv},
      primaryClass={cs.CV},
      url={https://arxiv.org/abs/1812.01717}, 
}

@misc{fan2026refdecoderenhancingvisualgeneration,
      title={RefDecoder: Enhancing Visual Generation with Conditional Video Decoding}, 
      author={Xiang Fan and Yuheng Wang and Bohan Fang and Zhongzheng Ren and Ranjay Krishna},
      year={2026},
      eprint={2605.15196},
      archivePrefix={arXiv},
      primaryClass={cs.CV},
      url={https://arxiv.org/abs/2605.15196}, 
}

@inproceedings{ni2023conditional,
  title     = {Conditional Image-to-Video Generation with Latent Flow Diffusion Models},
  author    = {Ni, Haomiao and Shi, Changhao and Li, Kai and Huang, Sharon X. and Min, Martin Renqiang},
  booktitle = {Proceedings of the IEEE/CVF Conference on Computer Vision and Pattern Recognition (CVPR)},
  pages     = {18444--18455},
  year      = {2023}
}

@inproceedings{pixelshuffle,
  author    = {Shi, Wenzhe and Caballero, Jose and Husz{\'a}r, Ferenc and Totz, Johannes and Aitken, Andrew P. and Bishop, Rob and Rueckert, Daniel and Wang, Zehan},
  title     = {Real-Time Single Image and Video Super-Resolution Using an Efficient Sub-Pixel Convolutional Neural Network},
  booktitle = {Proceedings of the IEEE Conference on Computer Vision and Pattern Recognition (CVPR)},
  pages     = {1874--1883},
  year      = {2016}
}

@misc{cosmostokenizer2024,
  title        = {Cosmos Tokenizer: A suite of image and video neural tokenizers},
  author       = {{NVIDIA}},
  year         = {2024},
  howpublished = {\url{https://github.com/NVIDIA/Cosmos-Tokenizer}},
  note         = {Archived Feb.\ 2025; superseded by \url{https://github.com/NVIDIA/Cosmos}}
}

@misc{yang2025cogvideoxtexttovideodiffusionmodels,
      title={CogVideoX: Text-to-Video Diffusion Models with An Expert Transformer}, 
      author={Zhuoyi Yang and Jiayan Teng and Wendi Zheng and Ming Ding and Shiyu Huang and Jiazheng Xu and Yuanming Yang and Wenyi Hong and Xiaohan Zhang and Guanyu Feng and Da Yin and Yuxuan Zhang and Weihan Wang and Yean Cheng and Bin Xu and Xiaotao Gu and Yuxiao Dong and Jie Tang},
      year={2025},
      eprint={2408.06072},
      archivePrefix={arXiv},
      primaryClass={cs.CV},
      url={https://arxiv.org/abs/2408.06072}, 
}

@misc{xu2026easyanimatehighperformancevideogeneration,
      title={EasyAnimate: High-Performance Video Generation Framework with Hybrid Windows Attention and Reward Backpropagation}, 
      author={Jiaqi Xu and Kunzhe Huang and Xinyi Zou and Yunkuo Chen and Bo Liu and MengLi Cheng and Jun Huang and Xing Shi},
      year={2026},
      eprint={2405.18991},
      archivePrefix={arXiv},
      primaryClass={cs.CV},
      url={https://arxiv.org/abs/2405.18991}, 
}

@misc{zhao2024cvvaecompatiblevideovae,
      title={CV-VAE: A Compatible Video VAE for Latent Generative Video Models}, 
      author={Sijie Zhao and Yong Zhang and Xiaodong Cun and Shaoshu Yang and Muyao Niu and Xiaoyu Li and Wenbo Hu and Ying Shan},
      year={2024},
      eprint={2405.20279},
      archivePrefix={arXiv},
      primaryClass={cs.CV},
      url={https://arxiv.org/abs/2405.20279}, 
}

@misc{wu2024improvedvideovaelatent,
      title={Improved Video VAE for Latent Video Diffusion Model}, 
      author={Pingyu Wu and Kai Zhu and Yu Liu and Liming Zhao and Wei Zhai and Yang Cao and Zheng-Jun Zha},
      year={2024},
      eprint={2411.06449},
      archivePrefix={arXiv},
      primaryClass={cs.CV},
      url={https://arxiv.org/abs/2411.06449}, 
}

@misc{tang2024vidtokversatileopensourcevideo,
      title={VidTok: A Versatile and Open-Source Video Tokenizer}, 
      author={Anni Tang and Tianyu He and Junliang Guo and Xinle Cheng and Li Song and Jiang Bian},
      year={2024},
      eprint={2412.13061},
      archivePrefix={arXiv},
      primaryClass={cs.CV},
      url={https://arxiv.org/abs/2412.13061}, 
}

@misc{tian2025reduciogenerating1kvideo,
      title={REDUCIO! Generating 1K Video within 16 Seconds using Extremely Compressed Motion Latents}, 
      author={Rui Tian and Qi Dai and Jianmin Bao and Kai Qiu and Yifan Yang and Chong Luo and Zuxuan Wu and Yu-Gang Jiang},
      year={2025},
      eprint={2411.13552},
      archivePrefix={arXiv},
      primaryClass={cs.CV},
      url={https://arxiv.org/abs/2411.13552}, 
}

@misc{chen2025deepcompressionautoencoderefficient,
      title={Deep Compression Autoencoder for Efficient High-Resolution Diffusion Models}, 
      author={Junyu Chen and Han Cai and Junsong Chen and Enze Xie and Shang Yang and Haotian Tang and Muyang Li and Yao Lu and Song Han},
      year={2025},
      eprint={2410.10733},
      archivePrefix={arXiv},
      primaryClass={cs.CV},
      url={https://arxiv.org/abs/2410.10733}, 
}

@misc{bfl2026flux2klein,
  title        = {{FLUX.2} [klein] {4B}},
  author       = {{Black Forest Labs}},
  year         = {2026},
  howpublished = {\url{https://huggingface.co/black-forest-labs/FLUX.2-klein-4B}},
  note         = {Model weights, Apache 2.0 license. Blog: \url{https://bfl.ai/blog/flux2-klein-towards-interactive-visual-intelligence}}
}

@misc{bfl2024flux1dev,
  title        = {{FLUX.1} [dev]},
  author       = {{Black Forest Labs}},
  year         = {2024},
  howpublished = {\url{https://huggingface.co/black-forest-labs/FLUX.1-dev}},
  note         = {12B rectified flow transformer, guidance-distilled; FLUX.1 [dev] Non-Commercial License. Code: \url{https://github.com/black-forest-labs/flux}}
}

@inproceedings{
guo,
title={Sample and Computation Redistribution for Efficient Face Detection},
author={Jia Guo and Jiankang Deng and Alexandros Lattas and Stefanos Zafeiriou},
booktitle={International Conference on Learning Representations},
year={2022},
url={https://openreview.net/forum?id=RhB1AdoFfGE}
}

@InProceedings{freeu, 
    author    = {Si, Chenyang and Huang, Ziqi and Jiang, Yuming and Liu, Ziwei},
    title     = {FreeU: Free Lunch in Diffusion U-Net},
    booktitle = {Proceedings of the IEEE/CVF Conference on Computer Vision and Pattern Recognition (CVPR)},
    month     = {June},
    year      = {2024},
    pages     = {4733-4743}
}

@inproceedings{fouriscale,
  title={Fouriscale: A frequency perspective on training-free high-resolution image synthesis},
  author={Huang, Linjiang and Fang, Rongyao and Zhang, Aiping and Song, Guanglu and Liu, Si and Liu, Yu and Li, Hongsheng},
  booktitle={European conference on computer vision},
  pages={196--212},
  year={2024},
  organization={Springer}
}

@inproceedings{phung2023wavelet,
  title={Wavelet diffusion models are fast and scalable image generators},
  author={Phung, Hao and Dao, Quan and Tran, Anh},
  booktitle={2023 IEEE/CVF Conference on Computer Vision and Pattern Recognition (CVPR)},
  pages={10199--10208},
  year={2023},
  organization={IEEE}
}

@article{meng2021sdedit,
  title={Sdedit: Guided image synthesis and editing with stochastic differential equations},
  author={Meng, Chenlin and He, Yutong and Song, Yang and Song, Jiaming and Wu, Jiajun and Zhu, Jun-Yan and Ermon, Stefano},
  journal={arXiv preprint arXiv:2108.01073},
  year={2021}
}

\newpage
\appendix
\section{Appendix}
\subsection{Additional Related Work}

\noindent \textbf{Cross-resolution regularization:}
Prior work treats resolution in autoencoders in one of two ways. The first treats it as a \emph{consistency} constraint: scale-consistency methods~\citep{srvae2025} regularize the latent so that representations agree across resolutions. SR-VAE~\citep{srvae2025}, for instance, requires that decoding a downscaled latent reproduce the correspondingly downscaled image. The second treats it as a \emph{capacity} limitation, assuming that detail lost at lower resolution cannot be represented by a smaller latent and must be addressed by enlarging it; DA-VAE~\citep{davae2026} follows this route, increasing latent capacity to capture details that emerge at higher resolutions. Unlike these methods, we neither regularize nor enlarge the latent, but distill detail from higher-resolution reconstructions into the decoder alone.

\textbf{Video VAEs:}
Modern latent video diffusion models rely on causal 3D autoencoders that compress a video both spatially and temporally, such as the Cosmos tokenizer~\citep{cosmostokenizer2024}, VidTok~\citep{tang2024vidtokversatileopensourcevideo}, CogVideoX~\citep{yang2025cogvideoxtexttovideodiffusionmodels}, Wan~2.1~\citep{wan2025wanopenadvancedlargescale} and EasyAnimate~\citep{xu2026easyanimatehighperformancevideogeneration}.
In addition, CV-VAE~\citep{zhao2024cvvaecompatiblevideovae} regularizes the video latent towards the latent of a pretrained image VAE so that image models can be reused for video, IV-VAE~\citep{wu2024improvedvideovaelatent} splits temporal compression into a keyframe branch and group causal convolutions, WF-VAE~\citep{wfvae2025} routes low-frequency energy through a wavelet branch, and Reducio~\citep{tian2025reduciogenerating1kvideo} compresses motion into an small latent conditioned on a content frame.

All of these retrain the full autoencoder and therefore define a new latent space.
In contrast, RefDecoder~\citep{fan2026refdecoderenhancingvisualgeneration} leaves the encoder and latent untouched and replaces only the decoder, injecting a high-fidelity reference frame into the decoding process through reference attention; designed for decoding in image-to-video generation.

\textbf{Frequency-aware diffusion models.} Several works apply frequency analysis inside the diffusion model rather than the VAE. 
FreeU~\citep{freeu} observes that the backbone of the diffusion U-Net mainly performs denoising, while its skip connections mainly carry high-frequency detail. At inference, it amplifies the backbone features to strengthen denoising, and reduces the low-frequency components of the skip features to avoid over-smoothing textures, improving generation quality without additional training. FouriScale~\citep{fouriscale} enables pretrained diffusion models to generate images above their training resolution without retraining. To avoid distortions that appear at higher resolutions, based on a frequency-domain analysis, replaces the convolution layers with dilated convolutions to preserve the image structure, and applies a low-pass filter to remove excess high frequency details, that appear at that resolution.
Wavelet Diffusion~\citep{phung2023wavelet} performs diffusion on wavelet subbands to speed up generation while preserving high-frequency detail. These methods modify the diffusion model or its sampling process. In contrast, {\ourmethod} focuses on improving the fine-grained reconstruction by the VAE decoder by keeping the latent fixed. Therefore, these two directions are complementary and can be combined together to improve performance.

\subsection{Design choices}
\label{app:design_choices}

\noindent \textbf{Why not downsample the teacher's reconstruction?} We upsample the student's reconstruction to resolve the resolution mismatch between teacher and student. Downsampling the teacher's reconstruction instead would irreversibly discard the high-frequency detail we aim to recover from the low-resolution latents in the first place.

\subsection{Implementation Details}
\label{sec:app-implementation}

\noindent \textbf{Implementation:} The hyperparameters for Stage 1 finetuning are in Table~\ref{tab:Stage1}. 
$\lambda_{\mathrm{sp}}$ is the weight of the steerable-pyramid term relative to $\ell_1$ and LPIPS, which both have unit weight. The band weights are from $L0$ to $L4$: $0.12$, $0.18$, $0.27$, $0.60$, $1.50$, along with $0.1$ and $0.05$ for high and low pass respectively.
Stage 2 (Sec. \ref{sec:stage2}) is only done for low channel VAEs where we observe the visible periodic grain artifacts. Starting from the Stage 1 weights, we post-tune for $5$ epochs with the standard LDM autoencoder objective~\citep{rombach2022highresolution}: $\ell_1$, LPIPS~\citep{lpips}, and a PatchGAN adversarial term~\citep{pix2pix} with an adaptive weight of $0.25$ on a subset of $100$k samples from the same dataset as Stage 1. 
All other hyperparameters are unchanged. We initialize the discriminator from the pretrained PatchGAN used in SD-VAE~\citep{rombach2022highresolution}. 
For SDXL-VAE, we train only on a randomly sampled subset of $200$k images from our training data, with $15$ epochs for Stage 1 and $2$ epochs for Stage 2, due to compute constraints. This was done to show the general applicability of \ourmethod \ to other VAEs.

\noindent \textbf{Data Preprocessing:}
For the image experiments, we train on a subset of approximately 1M images from the 50M LAION-Face~\citep{laion-face} collection. To ensure sufficient high-frequency detail at both training resolutions, we retain only images whose shorter side exceeds $512$ pixels. Each image is then resized to the two resolutions used during training ($512^2$ and $256^2$). 

\begin{table}[t]
\caption{\textbf{Stage 1 training configuration} (Sec.~\ref{sec:stage1}).}
\label{tab:Stage1}
\begin{center}
\small
\setlength{\tabcolsep}{6pt}
\setlength{\arrayrulewidth}{0.7pt}
\arrayrulecolor{rulegray}
\begin{tabular}{@{}l r r@{}}
\toprule
\rowcolor{hdrgray}
\textbf{Setting} & \textbf{Image} & \textbf{Video} \\
\midrule
\rowcolor{grouptint}
\multicolumn{3}{@{}l}{\textit{Setup}} \\
\quad Student resolution & $256^2$ & $416{\times}240$ \\
\quad Teacher resolution & $512^2$ & $832{\times}480$ \\
\quad Video length & -- & 5 frames \\
\addlinespace[2pt]
\rowcolor{grouptint}
\multicolumn{3}{@{}l}{\textit{Steerable pyramid}} \\
\quad Scales $\times$ orientations & $5\times4$ & $4\times4$ \\
\quad Subbands (incl.\ residuals) & 22 & 18 \\
\quad Weight, highpass ($H$) & 0.10 & 0.10 \\
\quad Weight, scales ($L0\to L4$) & 0.12--1.50 & 0.12--0.60 \\
\quad Weight, lowpass ($Lo$) & 0.05 & 0.05 \\
\quad $\lambda_{\mathrm{sp}}$ & 1.0 & 0.5 \\
\addlinespace[2pt]
\rowcolor{grouptint}
\multicolumn{3}{@{}l}{\textit{Optimization}} \\
\quad Epochs & 25 & 80 \\
\quad Learning rate & $10^{-5}$ & $10^{-4}$ \\
\quad Batch size & 192 & 384 \\
\quad EMA decay & 0.9999 & 0.9999 \\
\bottomrule
\end{tabular}
\end{center}
\end{table}

For video VAEs,  we train on  HumanVid~\citep{wang2024humanviddemystifyingtrainingdata} a 20K human-centric videos, keeping the the main video experiments in the same human-centric domain as the image ones. The original HumanVid data is a mix of landscape and portrait videos. Prior to training, we center every video on the person using a pose detector ~\citep{Jocher_Ultralytics_YOLO26_Unified_2026}, crop every frame to the size $832{\times}480$, yielding $18,455$ videos, used at two resolutions during the training: $832{\times}480{\times}5$ and $416{\times}240{\times}5$. 

\begin{figure}[h]
    \centering
    \includegraphics[width=1.0\linewidth]{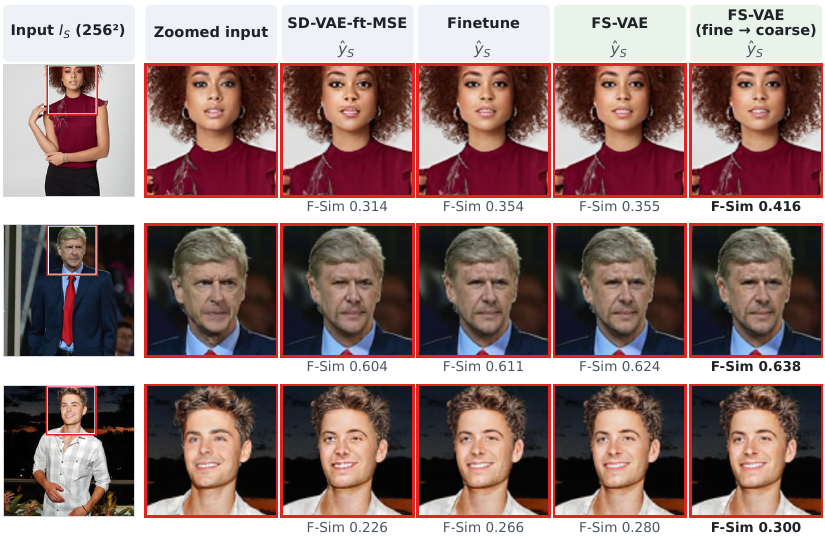}
\caption{Additional qualitative results comparing \ourmethod \ with the baseline~\citep{sdmse}, showing the recovery of fine facial detail at {\twofivesix} and the corresponding increase in F-Sim. We also show results for a different band introduction schedule that introduces bands progressively from fine to coarse every $5$ epochs (Sec.~\ref{sec:band-schedule}).}
    \label{fig:app-results-laion}
\end{figure}
\begin{table}[t]
\caption{\textbf{Reconstruction quality on the ImageNet-1k validation set (images) and the HumanVid \citep{wang2024humanviddemystifyingtrainingdata} validation set (videos).} Highlighted in green are {\ourmethod} while cream correspond to the baseline we train on. \emph{Italic}: best per latent-channel group; \textbf{bold}: best within each decoder-swap block (baseline, finetune, ours).}
\label{tab:main_val}
\begin{center}
\footnotesize
\setlength{\tabcolsep}{4pt}
\setlength{\arrayrulewidth}{0.7pt}
\arrayrulecolor{rulegray}
\begin{tabular}{@{}l ccccc@{}}
\toprule
\rowcolor{hdrgray}
Tokenizer & PSNR\,$\uparrow$ & SSIM\,$\uparrow$ & LPIPS\,$\downarrow$ & rFID\,$\downarrow$ & rFVD\,$\downarrow$ \\
\midrule
\rowcolor{sectiontint}
\multicolumn{6}{@{}l}{\textbf{Image VAEs}} \\
\addlinespace[2pt]
\rowcolor{grouptint}
\multicolumn{6}{@{}l}{\textit{32-channel latent}} \\
\quad DC-AE \citep{chen2025deepcompressionautoencoderefficient} & 25.000 & 0.677 & 0.157 & 0.65 & -- \\
\quad VA-VAE \citep{vavae2025} & 27.705 & 0.787 & 0.097 & 0.27 & -- \\
\quad FLUX.2-VAE (klein-4B) \citep{bfl2026flux2klein} & \emph{33.084} & \emph{0.918} & \emph{0.035} & \emph{0.10} & -- \\
\addlinespace[3pt]
\rowcolor{grouptint}
\multicolumn{6}{@{}l}{\textit{16-channel latent}} \\
\quad SD-3.5-VAE \citep{sd35} & 31.287 & 0.880 & 0.060 & 0.19 & -- \\
\quad FLUX.1-VAE (dev) \citep{bfl2024flux1dev} & \emph{32.866} & \emph{0.911} & \emph{0.044} & \emph{0.175} & -- \\
\addlinespace[3pt]
\rowcolor{grouptint}
\multicolumn{6}{@{}l}{\textit{4-channel latent}} \\
\quad SD-1.5-VAE \citep{rombach2022highresolution} & 25.830 & 0.721 & 0.145 & 0.86 & -- \\
\quad SD-XL-VAE \citep{podell2024sdxl} & \emph{27.376} & \emph{0.763} & \emph{0.121} & \emph{0.67} & -- \\
\quad EQ-VAE \citep{eqvae2025} & 25.967 & 0.723 & 0.141 & 0.82 & -- \\
\addlinespace[3pt]
\rowcolor{teachertint}
\quad SD-VAE ft-MSE \citep{sdmse} & 26.913 & 0.741 & 0.130 & \textbf{0.70} & -- \\
\rowcolor{ourstint}
\quad $+$ \textbf{\ourmethod}, stage 1 & \textbf{27.352} & \textbf{0.755} & \emph{\textbf{0.121}} & 1.91 & -- \\
\rowcolor{ourstint}
\quad $+$ \textbf{\ourmethod}, stage 1$+$2 & 27.041 & 0.748 & 0.123 & 1.18 & -- \\
\midrule
\rowcolor{sectiontint}
\multicolumn{6}{@{}l}{\textbf{Video VAEs}} \\
\addlinespace[2pt]
\rowcolor{grouptint}
\multicolumn{6}{@{}l}{\textit{16-channel latent}} \\
\quad WF-VAE-L \citep{wfvae2025} & 34.06 & 0.9383 & 0.1148 & 16.11 & \emph{3.16} \\
\quad Cosmos-Tokenizer \citep{cosmostokenizer2024} & 34.36 & 0.9417 & 0.1084 & 15.96 & 4.71 \\
\quad CogVideoX-VAE \citep{yang2025cogvideoxtexttovideodiffusionmodels} & 34.25 & 0.9420 & 0.1131 & 18.28 & 5.01 \\
\quad EasyAnimate-VAE v5.1 \citep{xu2026easyanimatehighperformancevideogeneration} & 33.60 & 0.9344 & 0.1101 & 16.22 & 4.66 \\
\quad CV-VAE \citep{zhao2024cvvaecompatiblevideovae} & 33.67 & 0.9344 & 0.1175 & 19.32 & 5.94 \\
\quad IV-VAE \citep{wu2024improvedvideovaelatent} & 34.45 & 0.9409 & 0.1057 & 15.67 & 4.01 \\
\quad Reducio-VAE (T/2) \citep{tian2025reduciogenerating1kvideo} & 33.44 & 0.9397 & 0.1119 & 16.17 & 8.15 \\
\addlinespace[3pt]
\rowcolor{teachertint}
\quad Wan~2.1 VAE \citep{wan2025wanopenadvancedlargescale} & 34.11 & 0.9403 & 0.1059 & \textbf{14.83} & 3.57 \\
\rowcolor{ourstint}
\quad $+$ \textbf{\ourmethod}, stage 1 & \textbf{34.28} & \textbf{0.9409} & \textbf{0.1042} & 15.75 & \textbf{3.48} \\
\addlinespace[3pt]
\rowcolor{teachertint}
\quad RefDecoder \citep{fan2026refdecoderenhancingvisualgeneration} & 34.33 & 0.9434 & 0.1076 & 16.49 & 5.59 \\
\quad $+$ finetune ($\mathcal{L}_{\mathrm{L1}}+\mathcal{L}_{\mathrm{LPIPS}}$) & \emph{\textbf{34.77}} & 0.9464 & 0.1033 & 15.19 & 3.84 \\
\rowcolor{ourstint}
\quad $+$ \textbf{\ourmethod}, stage 1 & 34.69 & \emph{\textbf{0.9466}} & \emph{\textbf{0.1011}} & \emph{\textbf{14.81}} & \textbf{3.40} \\
\bottomrule
\end{tabular}
\end{center}
\end{table}

\subsection{Additional Results}
\begin{figure}[t]
    \centering
    \includegraphics[width=0.9\linewidth]{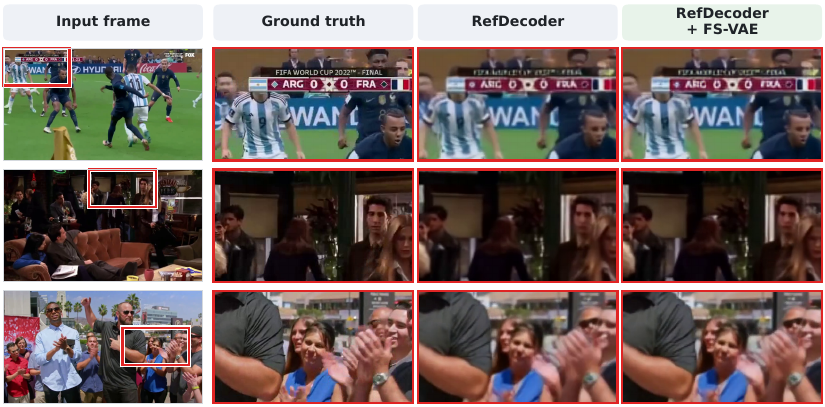}
    \caption{\textbf{Video Results on TokBench~\citep{tokbench2025}}, with \ourmethod \ applied to RefDecoder~\citep{fan2026refdecoderenhancingvisualgeneration}.}
    \label{fig:app-results-video}
\end{figure}

\begin{figure}[t]
    \centering
    \includegraphics[width=1\linewidth]{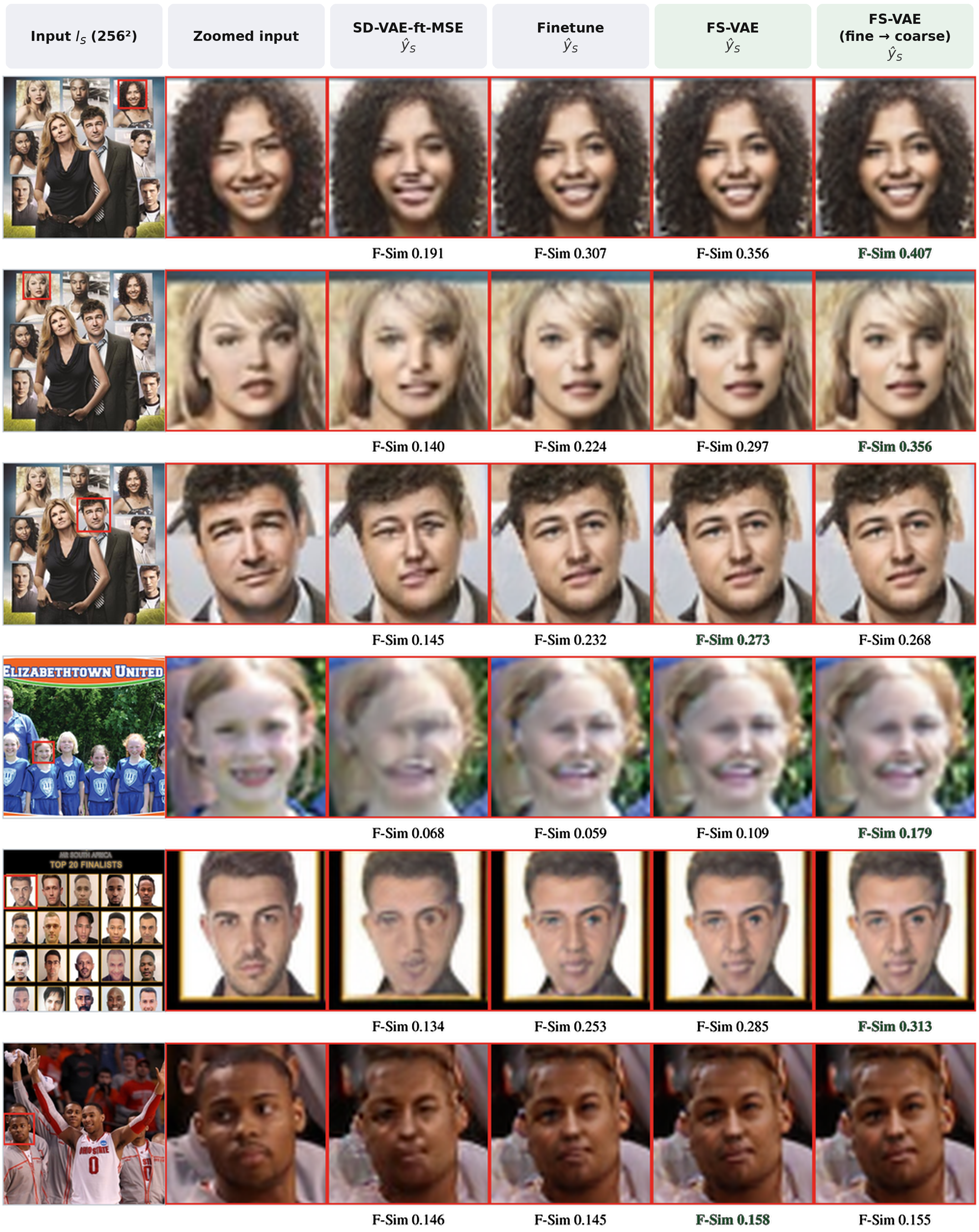}
    \caption{Additional qualitative results comparing \ourmethod\ with the baseline~\citep{sdmse}, showing the fine facial detail recovered at {\twofivesix}.}
    \label{fig:app-results-laion-b}
\end{figure}

To test the generalizability beyond faces, we also evaluate ~\ourmethod \ on the Imagenet-1K split~\citep{imagenet}. Stage 1 (Sec.~\ref{sec:stage1}) improves PSNR, SSIM, and LPIPS over the baseline~\citep{sdmse}, nearly matching SDXL-VAE~\citep{podell2024sdxl}, but it also increases rFID. Stage~2 (Sec.~\ref{sec:stage2}) reduces rFID, although it remains slightly above the baseline, at the cost of a small drop in PSNR and SSIM. We expect longer Stage~2 training to further reduce rFID.
On HumanVid~\citep{wang2024humanviddemystifyingtrainingdata} validation split (Table~\ref{tab:main_val}, notice that Wan 2.1~\citep{wan2025wanopenadvancedlargescale} with \ourmethod \ improves PSNR ($34.11 \rightarrow 34.28$), SSIM, LPIPS and rFVD ($3.57 \rightarrow 3.48$) over the teacher. We also see similar improvement with using \ourmethod \ with RefDecoder~\citep{fan2026refdecoderenhancingvisualgeneration}. This shows our method is complementary to the architectural changes. The improvement in rFVD suggests it improves temporal consistency. We show additional qualitative results in  Figures~\ref{fig:app-results-laion}, \ref{fig:app-results-laion-b}, and~\ref{fig:app-results-video}.



\clearpage

\subsection{Additional Ablations}

\subsubsection{Distillation Target}
\label{sec:teacher-gt}
We ablate two targets for our Stage 1 (Sec. \ref{sec:stage1}): the teacher reconstructions at \fiveonetwo and the ground truth images at \fiveonetwo. 
Using the teacher gives better image quality metrics and a higher TokBench F-Sim. While ground truth has slightly better rFID in Stage 1, their values are pretty close in Stage 2.  We attribute this to that the teacher is produced by the same VAE at a higher resolution, it serves a soft target and only has details that the model can represent at an increased latent size. We show the results in Table \ref{tab:ablation-target}.

\begin{table}[h]
\small
\caption{\small \textbf{Teacher reconstruction vs.\ ground truth:} We compare two targets for our distillation objective, the teacher reconstruction at {\fiveonetwo} and the ground truth at {\fiveonetwo}. The teacher target gives better image quality and a higher F-Sim, while the ground-truth target is slightly better on rFID. Evaluated on TokBench faces.}
\label{tab:ablation-target}
\begin{center}
\setlength{\tabcolsep}{6pt}
\renewcommand{\arraystretch}{1.12}
\begin{tabular}{@{}l ccccc@{}}
\toprule
Distillation target & PSNR\,$\uparrow$ & SSIM\,$\uparrow$ & LPIPS\,$\downarrow$ & rFID\,$\downarrow$ & F-Sim\,$\uparrow$ \\
\midrule
\rowcolor{teacherbg}
SD-VAE ft-MSE & 26.15 & 0.7703 & 0.1536 & 7.86 & 0.4542 \\
\midrule
\rowcolor{groupbg}
\multicolumn{6}{@{}l}{\color{grouptext}\textit{Stage 1: Distillation}} \\
\quad teacher reconstruction\ @\fiveonetwo & \best{26.36} & \best{0.7804} & 0.1525 & 9.04 & \best{0.4729} \\
\quad ground truth @\fiveonetwo & 26.18 & 0.7766 & \best{0.1519} & \best{8.58} & 0.4669 \\
\midrule
\rowcolor{groupbg}
\multicolumn{6}{@{}l}{\color{grouptext}\textit{Stage 1 $+$ 2: $+$ adversarial post-tuning }} \\
\quad from teacher reconstruction target & 26.15 & \best{0.7760} & \best{0.1503} & 7.77 & \best{0.4667} \\
\quad from ground truth target & 26.15 & 0.7749 & 0.1510 & \best{7.73} & 0.4638 \\
\bottomrule
\end{tabular}
\end{center}
\end{table}

\subsubsection{Band schedule}
\label{sec:band-schedule}
In this analysis, we explore when to activate the steerable bands in two settings. For the first one, we introduce all the bands from the start of the training. In second setting, we introduce every level of bands at a $5$ epoch interval, starting with $L0$ at $0$, $L1$ at $5$ and so on. We combine residual high pass and low pass bands with $L0$ and $L4$ respectively. We also increase the weight of the newly introduced bands to its full weight over a ramp of $2$ epochs. Introducing the bands from fine to coarse keeps the finer bands from being dominated by the coarser ones early in training, and gives them more training time, which in turn leads slightly better fine-grained details as seen in Figure~\ref{fig:app-results-laion-b} (rightmost column). The two approaches yielded very similar results, with the all band introduction at the start, giving a better increase in F-Sim score and better image quality metrics, while fine to coarse band introduction gave better rFID as in shown in Table~\ref{tab:ablation-bands}.
\begin{table}[h]
\caption{\textbf{Effect of the band schedule:} We analyze when to introduce the steerable pyramid bands and study two settings: introducing them all at once at the start, and introducing them at a $5$-epoch interval starting from the finest band. Evaluated on TokBench faces.}
\label{tab:ablation-bands}
\begin{center}
\small
\setlength{\tabcolsep}{6pt}
\renewcommand{\arraystretch}{1.12}
\begin{tabular}{@{}l ccccc@{}}
\toprule
Band schedule & PSNR\,$\uparrow$ & SSIM\,$\uparrow$ & LPIPS\,$\downarrow$ & rFID\,$\downarrow$ & F-Sim\,$\uparrow$ \\
\midrule
\rowcolor{teacherbg}
SD-VAE ft-MSE & 26.15 & 0.7703 & 0.1536 & 7.86 & 0.4542 \\
\midrule
\rowcolor{groupbg}
\multicolumn{6}{@{}l}{\color{grouptext}\textit{Stage 1: Self-distillation}} \\
\quad All bands from epoch 0 & \best{26.36} & \best{0.7804} & 0.1525 & \best{9.04} & 0.4729 \\
\quad Fine to coarse band introduction & 26.33 & 0.7796 & \best{0.1523} & 9.06 & \best{0.4734} \\
\midrule
\rowcolor{groupbg}
\multicolumn{6}{@{}l}{\color{grouptext}\textit{Stage 1 $+$ 2: $+$ adversarial post-tuning}} \\
\quad  All bands at epoch 0 stage 1 & \best{26.15} & \best{0.7760} & \best{0.1503} & 7.77 & \best{0.4667} \\
\quad Fine to coarse band introduction stage 1 & 25.97 & 0.7718 & \best{0.1503} & \best{7.40} & 0.4623 \\
\bottomrule
\end{tabular}
\end{center}
\end{table}

\subsubsection{Magnitude-Only vs.\ Magnitude and Phase Matching}
\label{app:phase}

Our goal is to recover the right amount of fine detail in each frequency band. Our distillation loss (Eq.~\ref{eq:relband}) therefore operates on the magnitude maps $a_k = |P_k(\cdot)|$ of each subband $k$, which capture how much detail each band contains, and discards their phase. To evaluate this choice, we replace the magnitude maps with the complex coefficients $P_k(\hat{y}_T)$ and $P_k(\hat{y}_S)$, so that the loss matches both magnitude and phase.

\begin{figure}[h]
\centering
\includegraphics[width= 0.6\linewidth]{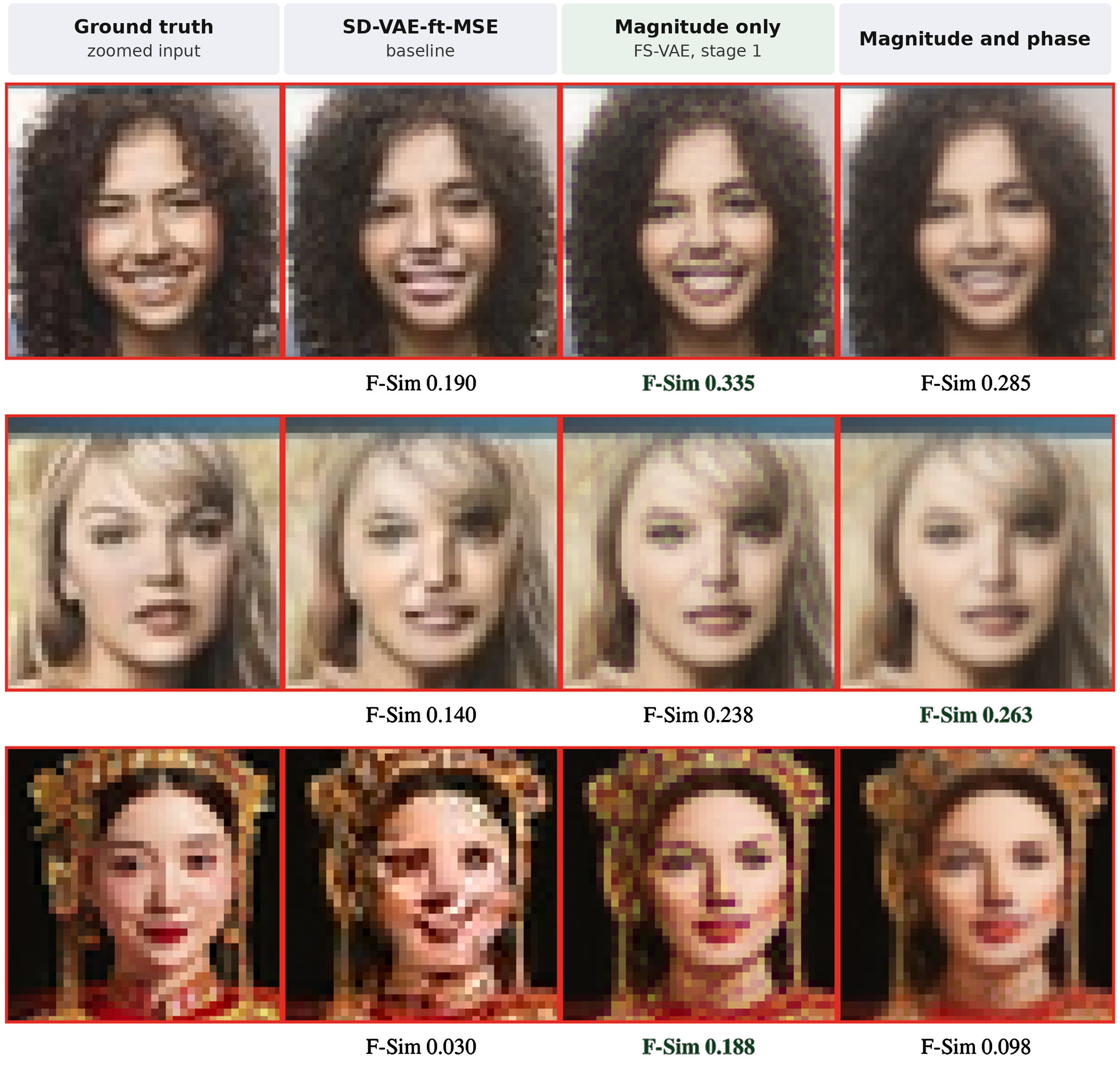}

\caption{\textbf{Effect of phase matching.} Matching phase as well as magnitude blurs fine details such as eyes and teeth.}
\label{fig:phase}
\end{figure}

As shown in Table~\ref{tab:phase}, matching phase slightly improves PSNR, SSIM, and F-Sim, but substantially worsens the perceptual metrics, LPIPS ($0.1525 \rightarrow 0.1607$) and rFID ($9.04 \rightarrow 11.22$), and Figure~\ref{fig:phase} shows that the reconstructions become noticeably blurrier. Matching phase therefore makes the target much stricter across resolutions, because the teacher and student do not share exact spatial positions. In addition to the magnitude loss,  $\mathcal{L}_{\text{L1}}$ and $\mathcal{L}_{\text{LPIPS}}$ terms in Eq.~\ref{eq:strloss} keep the reconstruction close to the ground truth.

\begin{table}[h]
\caption{\textbf{Magnitude-only vs.\ magnitude and phase matching:} We compare matching only the magnitudes of the steerable-pyramid coefficients, as in {\ourmethod}, with matching the full complex coefficients. Stage 1 on SD-VAE ft-MSE, evaluated on TokBench faces.}
\label{tab:phase}
\begin{center}
\small
\setlength{\tabcolsep}{6pt}
\renewcommand{\arraystretch}{1.12}
\begin{tabular}{@{}l ccccc@{}}
\toprule
Steerable-pyramid loss & PSNR\,$\uparrow$ & SSIM\,$\uparrow$ & LPIPS\,$\downarrow$ & rFID\,$\downarrow$ & F-Sim\,$\uparrow$ \\
\midrule
\rowcolor{teacherbg}
SD-VAE ft-MSE & 26.15 & 0.7703 & 0.1536 & 7.86 & 0.4542 \\
\midrule
\rowcolor{groupbg}
\multicolumn{6}{@{}l}{\color{grouptext}\textit{Stage 1: Self-distillation}} \\
\quad Magnitude and phase & \best{26.83} & \best{0.7868} & 0.1607 & 11.22 & \best{0.4753} \\
\quad Magnitude only ({\ourmethod}) & 26.36 & 0.7804 & \best{0.1525} & \best{9.04} & 0.4729 \\
\bottomrule
\end{tabular}
\end{center}
\end{table}

\subsubsection{Two-Stage vs.\ Joint Training}
\label{app:twostage}

Our training separates frequency-aware distillation (Stage 1, Sec.~\ref{sec:stage1}) from adversarial post-tuning (Stage 2, Sec.~\ref{sec:stage2}). To evaluate this design, we compare it with two alternatives (Table~\ref{tab:twostage}).

\textbf{Alternative 1: Joint training.} Here, we optimize $\mathcal{L}_{\text{L1}}$, $\mathcal{L}_{\text{LPIPS}}$, $\mathcal{L}_{\text{GAN}}$, and $\mathcal{L}_{\text{dist}}$ together in a single stage. Joint training gives a slightly better rFID ($7.76 \rightarrow 7.47$) but a lower F-Sim ($0.4667 \rightarrow 0.4602$) than our two-stage training. It is also more expensive: the discriminator adds about 50\% to the training time per step, and joint training pays this cost for the entire run (Appendix~\ref{app:cost}).

\textbf{Alternative 2: Keeping $\mathcal{L}_{\text{dist}}$ during Stage 2.} Here, we follow our two-stage training but keep the steerable-pyramid loss active during adversarial post-tuning. This slightly improves F-Sim ($0.4667 \rightarrow 0.4684$) but worsens rFID ($7.76 \rightarrow 8.10$).

\begin{figure}[t]
    \centering
    \includegraphics[width=0.7\linewidth]{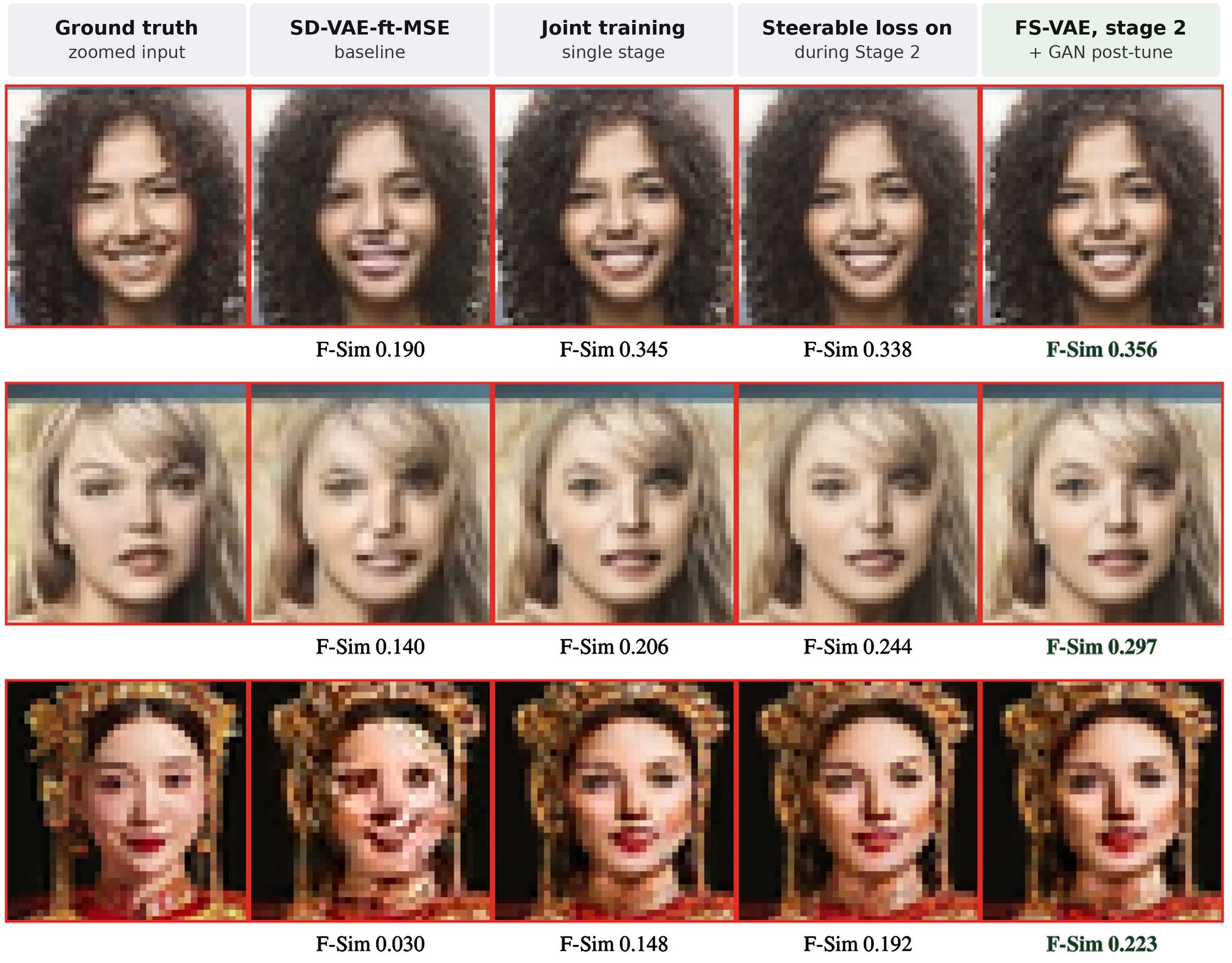}
    \caption{\textbf{Two-stage vs.\ joint training} (Table~\ref{tab:twostage}). Optimizing all losses jointly in a single stage, or keeping $\mathcal{L}_{\text{dist}}$ active during Stage 2, recovers less facial detail than {\ourmethod} with separate adversarial post-tuning. F-Sim is shown below each image for these examples.}
    \label{fig:twostage}
\end{figure}

Neither alternative improves the overall trade-off (Figure ~\ref{fig:twostage}). With two stages, we decouple the objectives: Stage 1 focuses on recovering fine-grained detail, and Stage 2 on removing the resulting periodic artifacts with limited additional training. Moreover, Stage 2 is not always required, as shown for RefDecoder (Table~\ref{tab:main}). 

\begin{table}[t]
\caption{\textbf{Two-stage vs.\ joint training:} We compare our two-stage training with optimizing all losses jointly, and with keeping the steerable-pyramid loss active during Stage 2. SD-VAE ft-MSE, evaluated on TokBench faces.}
\label{tab:twostage}
\begin{center}
\small
\setlength{\tabcolsep}{6pt}
\renewcommand{\arraystretch}{1.12}
\begin{tabular}{@{}l ccccc@{}}
\toprule
Training & PSNR\,$\uparrow$ & SSIM\,$\uparrow$ & LPIPS\,$\downarrow$ & rFID\,$\downarrow$ & F-Sim\,$\uparrow$ \\
\midrule
\rowcolor{teacherbg}
SD-VAE ft-MSE & 26.15 & 0.7703 & 0.1536 & 7.86 & 0.4542 \\
\midrule
\rowcolor{groupbg}
\multicolumn{6}{@{}l}{\color{grouptext}\textit{Alternatives}} \\
\quad Joint training & 25.90 & 0.7679 & 0.1512 & \best{7.47} & 0.4602 \\
\quad Stage 1+2, $\mathcal{L}_{\text{dist}}$ kept in Stage 2 & 26.17 & 0.7769 & 0.1505 & 8.10 & 0.4684 \\
\midrule
\rowcolor{groupbg}
\multicolumn{6}{@{}l}{\color{grouptext}\textit{{\ourmethod}}} \\
\quad Stage 1 & \best{26.36} & \best{0.7804} & 0.1525 & 9.04 & \best{0.4729} \\
\quad Stage 1+2 & 26.15 & 0.7760 & \best{0.1503} & 7.76 & 0.4667 \\
\bottomrule
\end{tabular}
\end{center}
\end{table}

\subsection{Additional Visual Comparisons of Supervision Targets}
\label{app:ablation_visuals_more}
\begin{figure}[t]
    \centering
    \includegraphics[width=\linewidth]{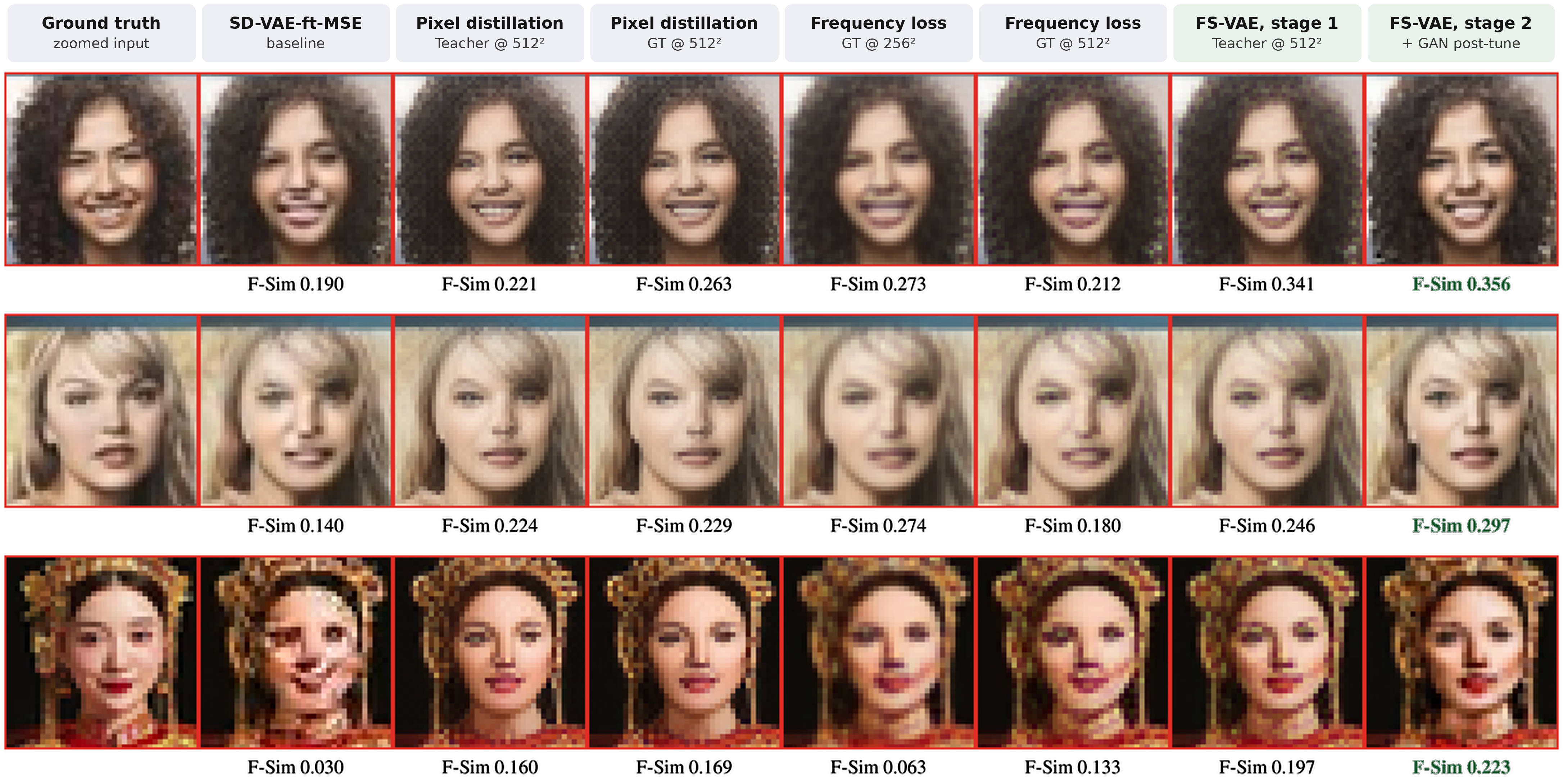}
    \caption{\textbf{Visual comparison of supervision targets} (Table~\ref{tab:ablation_source}). Each row shows a different face from TokBench at $256^2$, with F-Sim below each reconstruction for these examples. {\ourmethod} restores the most facial detail across all examples.}
    \label{fig:ablation_visuals_more}
\end{figure}

Figure~\ref{fig:ablation_visuals_more} shows additional examples for the ablation in Table~\ref{tab:ablation_source}. Across faces with different hairstyles, accessories, and backgrounds, the trends are consistent. Pixel-level distillation with $\mathcal{L}_{\text{L1}}$ and $\mathcal{L}_{\text{LPIPS}}$ from a $512^2$ target does not reconstruct fine-grained facial features well, producing an unnatural or distorted appearance around the eyes and mouth. The frequency loss $\mathcal{L}_{\text{dist}}$ with a ground-truth target blurs the face ($256^2$) or introduces color artifacts around the mouth ($512^2$). Only {\ourmethod}, which applies $\mathcal{L}_{\text{dist}}$ with the $512^2$ teacher $\hat{y}_T$, consistently restores sharp eyes, teeth, and facial structure. For reference, we also show {\ourmethod} after Stage 2, which further removes the grain artifacts of Stage 1.

\subsection{Training Cost}
\label{app:cost}

The steerable pyramid is a fixed transform with no learnable parameters, so it adds little cost. A GAN loss instead trains a discriminator alongside the decoder, which needs a second optimizer and an extra forward and backward pass at every step. Table~\ref{tab:cost} reports the training time per batch (batch size 48). Adding the steerable-pyramid loss to L1 + LPIPS increases time by only 4.5\%, while adding the GAN loss increases it by 49.7\%. {\ourmethod} uses the GAN loss only during the short Stage 2 (5 epochs on 100K images), while fine-tuning uses it for the entire training. This makes \ourmethod{} much faster and simpler to train.

\begin{table}[h]
\centering
\scriptsize
\setlength{\tabcolsep}{5pt}
\caption{\textbf{Training time per batch} (batch size 48).}
\label{tab:cost}
\begin{tabular}{lcc}
\toprule
Loss & ms / batch$\downarrow$ & vs.\ L1 + LPIPS \\
\midrule
L1 + LPIPS & 733.9 & -- \\
+ steerable pyramid ({\ourmethod}, stage 1) & 766.7 & +4.5\% \\
+ GAN (conventional fine-tuning) & 1098.6 & +49.7\% \\
+ steerable pyramid + GAN & 1126.2 & +53.4\% \\
\bottomrule
\end{tabular}
\end{table}

\subsection{Beyond Faces: Text Reconstruction}
\label{app:text}

To test whether {\ourmethod} helps beyond faces, we evaluate text using TokBench's ~\citep{tokbench2025} text accuracy (T-ACC), which runs OCR on the reconstruction and measures word-level accuracy against the ground truth. Our training data contains no text. {\ourmethod} still improves T-ACC at all text sizes, with the largest gain on the smallest text (Table~\ref{tab:text}), consistent with our face results (Table~\ref{tab:fsim-facesize}). Training on text-rich data could improve this further.

\begin{table}[h]
\centering
\scriptsize
\setlength{\tabcolsep}{5pt}
\caption{\textbf{Text recognition accuracy (T-ACC) by text size} on TokBench at $256^2$, with the relative gain as a green subscript.}
\label{tab:text}
\begin{tabular}{lccc}
\toprule
 & \multicolumn{3}{c}{\textbf{Text size}} \\
\cmidrule(lr){2-4}
Model & 0.02--0.03 & 0.03--0.04 & 0.04--1.00 \\
\midrule
SD-VAE-ft-MSE & 2.96 & 13.69 & 60.45 \\
{\ourmethod} & \textbf{3.35}$_{\textcolor{ForestGreen}{+13.2\%}}$ & \textbf{14.62}$_{\textcolor{ForestGreen}{+6.8\%}}$ & \textbf{61.73}$_{\textcolor{ForestGreen}{+2.1\%}}$ \\
\bottomrule
\end{tabular}

\end{table}

\subsection{Generalization Beyond $256^2$}
\label{app:resolution}

Our main experiments focus on $256^2$ inputs, which yield $4\times$ fewer latent tokens than $512^2$ inputs and substantially reduce the cost of generation. To evaluate whether {\ourmethod} generalizes beyond this setting, we conduct two additional experiments.

\textbf{Cross-resolution evaluation:} We evaluate the decoder trained with a $512^2$ teacher and a $256^2$ student directly on $512^2$ inputs, without any training at this resolution. Following Sec.~\ref{sec:main_results}, we report F-Sim across TokBench face scales $s$ in Table~\ref{tab:res512}. {\ourmethod} improves F-Sim on small faces, by \textcolor{ForestGreen}{$+5.1\%$} for $s < 0.1$ and \textcolor{ForestGreen}{$+2.8\%$} for $s \in [0.1, 0.2)$. As at $256^2$ (Table~\ref{tab:fsim-facesize}), the improvements taper off as face scale increases.

\textbf{Higher-resolution training:} We train Stage 1 with a $1024^2$ teacher and a $512^2$ student on a subset of 100K images from LAION-Face~\citep{laion-face}, keeping the architecture and loss formulation unchanged. As shown in Table~\ref{tab:res1024}, {\ourmethod} improves PSNR ($29.83 \rightarrow 30.01$), SSIM ($0.8434 \rightarrow 0.8504$), and F-Sim ($0.6059 \rightarrow 0.6158$) over SD-VAE-ft-MSE at $512^2$. Together with our video experiments, which operate at $416 \times 240$ (Table~\ref{tab:main}), these results show that {\ourmethod} is not limited by a specific resolution, and can be applied to a other resolution pairs.

\begin{table}[h]
\centering
\scriptsize
\begin{minipage}[b]{0.60\linewidth}
\centering
\setlength{\tabcolsep}{2pt}
\caption{\textbf{F-Sim by face size at $512^2$}, with {\ourmethod} trained only at $256^2$. Relative gain shown as a green subscript.}
\label{tab:res512}
\begin{tabular}[b]{lcccc}
\toprule
 & \multicolumn{4}{c}{\textbf{Face size (relative scale $s$)}} \\
\cmidrule(lr){2-5}
Model & $s<0.1$ & $0.1$--$0.2$ & $0.2$--$0.3$ & $s>0.3$ \\
\midrule
SD-VAE-ft-MSE & 0.3794 & 0.5498 & 0.8222 & 0.9545 \\
{\ourmethod}, stage 1 & \textbf{0.3989}$_{\textcolor{ForestGreen}{+5.1\%}}$ & \textbf{0.5654}$_{\textcolor{ForestGreen}{+2.8\%}}$ & \textbf{0.8255}$_{\textcolor{ForestGreen}{+0.4\%}}$ & \textbf{0.9549}$_{\textcolor{ForestGreen}{+0.0\%}}$ \\
\bottomrule
\end{tabular}
\end{minipage}\hfill
\begin{minipage}[b]{0.37\linewidth}
\centering
\setlength{\tabcolsep}{2.5pt}
\caption{\textbf{Training with a $1024^2$ teacher and a $512^2$ student}, evaluated at $512^2$.}
\label{tab:res1024}
\begin{tabular}[b]{lccc}
\toprule
Model & PSNR$\uparrow$ & SSIM$\uparrow$ & F-Sim$\uparrow$ \\
\midrule
SD-VAE-ft-MSE & 29.83 & 0.8434 & 0.6059 \\
{\ourmethod}, stage 1 & \textbf{30.01} & \textbf{0.8504} & \textbf{0.6158} \\
\bottomrule
\end{tabular}
\end{minipage}

\end{table}

\clearpage
\subsection{Additional Details for Diffusion compatibility}
\label{sec:diffusion}
\label{app:gen_examples}

\begin{figure}[h]
    \centering
    \includegraphics[width=0.9\linewidth]{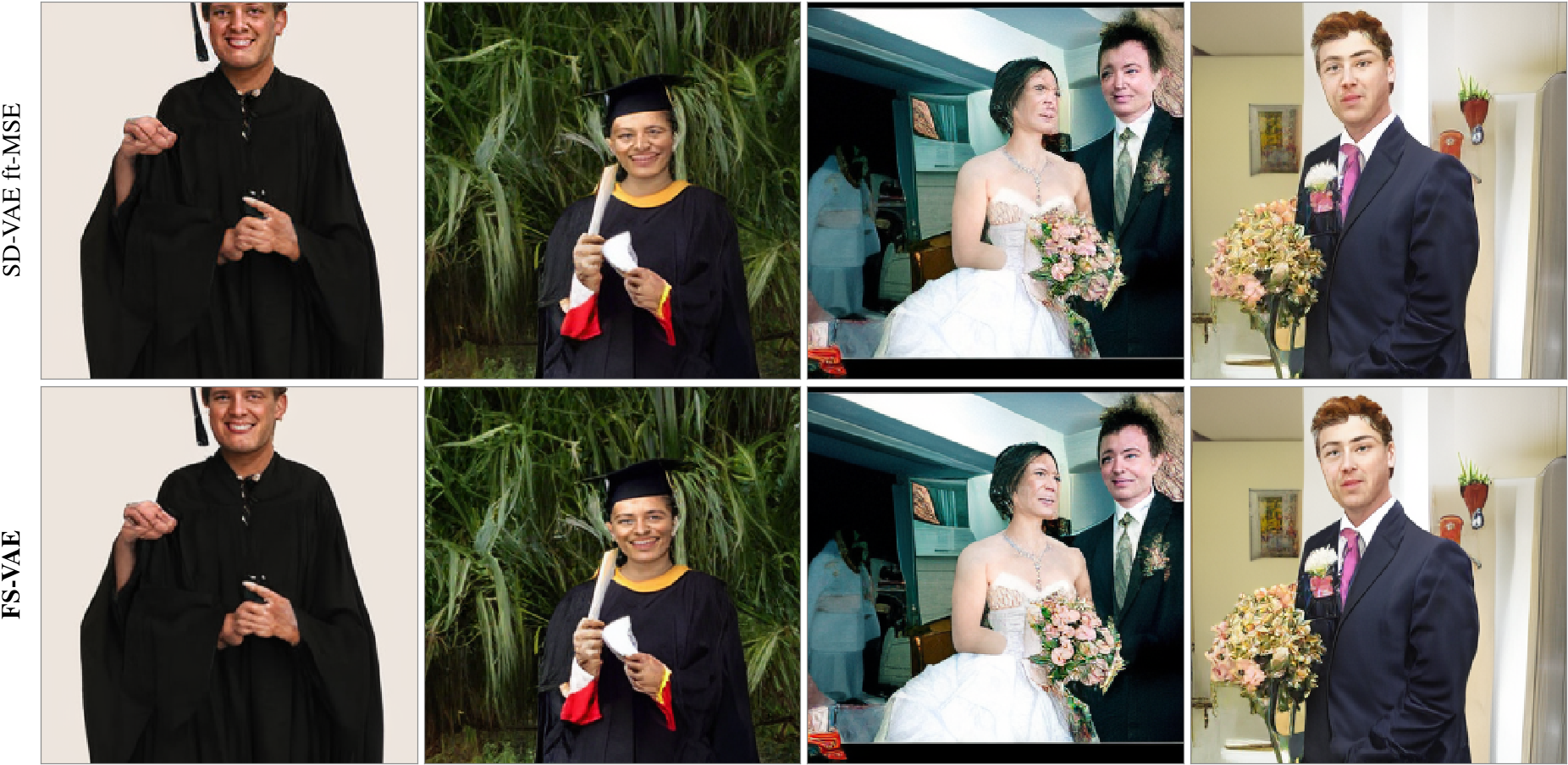}
    \caption{\textbf{Compatibility with diffusion models.} Generations from DiT-XL/2~\citep{dit} decoded with the baseline decoder~\citep{sdmse} and with {\ourmethod}. Both decode the \emph{same} sampled latents, so any improvement comes from the decoder alone. {\ourmethod} recovers noticeably more facial detail, particularly around the eyes, mouth, and nose.}
    \label{fig:diffusion}
\end{figure}

\begin{table}[h]
\caption{\textbf{Video editing with SDEdit:} We decode the same edited latents with the released RefDecoder checkpoint and with {\ourmethod}. Each cell shows RefDecoder / {\ourmethod}. Strength $0$ corresponds to reconstruction only. \emph{Flicker} measures temporal stability as the average frame-to-frame change of the decoded video, divided by that of the real video: a value of $1$ means the video is as stable as the real one, and higher values indicate more flicker.}
\label{tab:video_editing}
\begin{center}
\small
\setlength{\tabcolsep}{6pt}
\renewcommand{\arraystretch}{1.12}
\begin{tabular}{@{}l ccc@{}}
\toprule
Strength & PSNR\,$\uparrow$ & LPIPS\,$\downarrow$ & Flicker\,($\rightarrow 1$) \\
\midrule
\rowcolor{groupbg}
\multicolumn{4}{@{}l}{\color{grouptext}\textit{HumanVid}} \\
\quad 0 & 35.65 / \textbf{36.00} & .0427 / \textbf{.0411} & 1.03 / \textbf{0.95} \\
\quad 0.3 & 25.13 / \textbf{25.32} & .2571 / \textbf{.2507} & 2.11 / \textbf{1.93} \\
\quad 0.5 & 21.81 / \textbf{22.02} & .3560 / \textbf{.3484} & 3.13 / \textbf{2.85} \\
\quad 0.7 & 18.87 / \textbf{19.02} & .4475 / \textbf{.4413} & 3.83 / \textbf{3.46} \\
\midrule
\rowcolor{groupbg}
\multicolumn{4}{@{}l}{\color{grouptext}\textit{TokBench}} \\
\quad 0 & \textbf{34.11} / 34.08 & \textbf{.0468} / .0491 & 1.14 / \textbf{1.08} \\
\quad 0.3 & 23.18 / \textbf{23.29} & .2916 / \textbf{.2875} & 2.30 / \textbf{2.13} \\
\quad 0.5 & 19.76 / \textbf{19.90} & .4200 / \textbf{.4139} & 3.30 / \textbf{2.99} \\
\quad 0.7 & 15.90 / \textbf{16.10} & .5640 / \textbf{.5591} & 4.64 / \textbf{3.77} \\
\bottomrule
\end{tabular}
\end{center}
\end{table}


\end{document}